\documentclass{article} 
\usepackage{iclr2027_conference,times}

\usepackage{amsmath,amsfonts,bm}

\def\eqref#1{equation~\ref{#1}}

\def\1{\bm{1}}

\DeclareMathAlphabet{\mathsfit}{\encodingdefault}{\sfdefault}{m}{sl}
\SetMathAlphabet{\mathsfit}{bold}{\encodingdefault}{\sfdefault}{bx}{n}

\newcommand{\E}{\mathbb{E}}

\usepackage{hyperref}
\usepackage{url}

\usepackage{graphicx}
\usepackage{subcaption}
\usepackage{amsmath, amssymb, amsthm}

\newtheorem{theorem}{Theorem}

\newtheorem{proposition}[theorem]{Proposition}

\usepackage{xcolor}

\iclrfinalcopy

\title{Standard Evaluation Metrics for Generative Image Models Do Not Isolate and May Reward Hallucinations}

\author{
  Andreas Sideras$^{1,2}$, Elias Zavitsanos$^{1}$, George Vouros$^{2}$ \& Georgios Paliouras$^{1}$ \\
  $^{1}$Institute of Informatics and Telecommunications, NCSR ``Demokritos'', Athens, Greece \\
  $^{2}$Department of Digital Systems, University of Piraeus, Piraeus, Greece \\
  \texttt{\{andreasideras,izavits,paliourg\}@iit.demokritos.gr}, \texttt{georgev@unipi.gr}
}

\begin{document}

\maketitle

\begin{abstract}
We reveal an important problem with standard evaluation metrics for image generation: they cannot distinguish two kinds of flawed samples, \emph{poor inliers} and \emph{hallucinations}. Poor inliers preserve the semantic properties that define the target distribution but are rendered imperfectly (e.g., blurred). Hallucinations violate them, while often looking plausible. The distinction is semantic rather than visual, and it determines the remedy. We show that the metrics' scores are consistent with many combinations of the two failures, so a model that hallucinates more but renders better inliers can score as well as or better than one that hallucinates less, and that adding hallucinations can even improve the score. We then analyse what governs their response to hallucinations relative to inlier quality. Controlled experiments and trained generators show that extractors often embed hallucinations near inliers, so degraded inliers can score worse than them, and that, even when features separate them, per-sample scores often do not. When hallucinations are scored far from inliers, averaging dilutes them, while a statistic over the most atypical samples recovers them and ranks models differently.
\end{abstract}

\section{Introduction}

Despite their success, generative models still produce samples that do not belong to the
target data distribution. Originally coined for large language models (LLMs), the term
\emph{hallucination} describes instances where models generate confident outputs that
diverge from input facts or reality \citep{zhang-etal-2025-sirens}. Many works
now evaluate how much of it they produce \citep{janiak-etal-2025-illusion} and how to
reduce it \citep{tonmoy2024comprehensive}. The term has since transferred to
vision-language models (VLMs), with the same concerns and objectives
\citep{liu2024survey}. In these language models the failure is semantic: the output is fluent, confidently asserted and false against a reference standard, such as the input documents in summarisation or world knowledge in open-ended generation
\citep{maynez-etal-2020-faithfulness, li2023halueval}.

\newcommand{\tcell}[1]{\makebox[0.15\linewidth][c]{#1}}
\begin{figure}[h]
  \centering
  \setlength{\tabcolsep}{1.5pt}
  \renewcommand{\arraystretch}{0.8}
  \begin{tabular}{ccc@{\hspace{14pt}}ccc}
    \multicolumn{3}{c}{\textbf{CelebA-HQ} {\small(StyleGAN2)}} &
    \multicolumn{3}{c}{\textbf{11k Hands} {\small(ADM)}} \\[2pt]
    \includegraphics[width=0.15\linewidth]{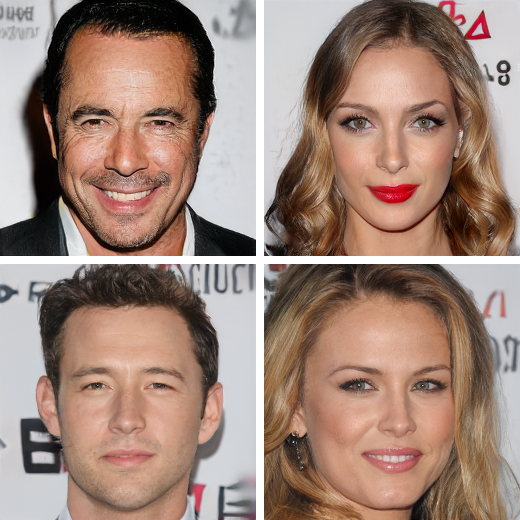} &
    \includegraphics[width=0.15\linewidth]{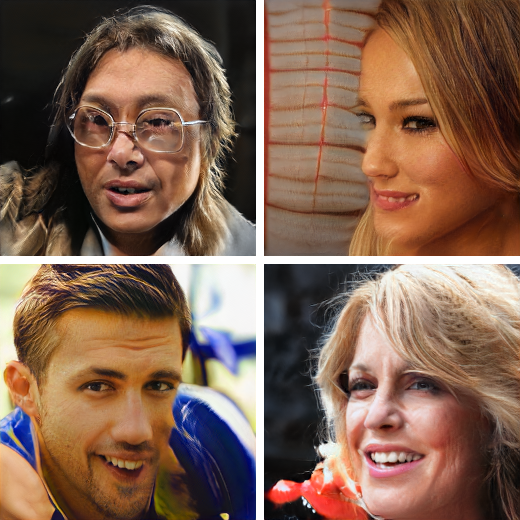} &
    \includegraphics[width=0.15\linewidth]{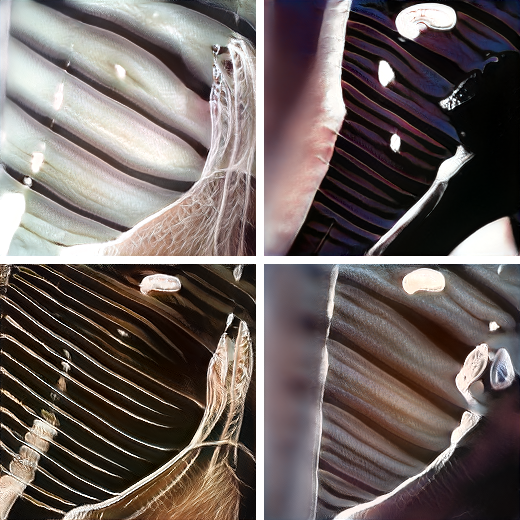} &
    \includegraphics[width=0.15\linewidth]{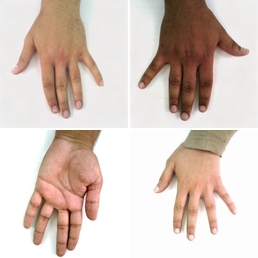} &
    \includegraphics[width=0.15\linewidth]{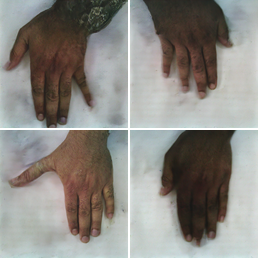} &
    \includegraphics[width=0.15\linewidth]{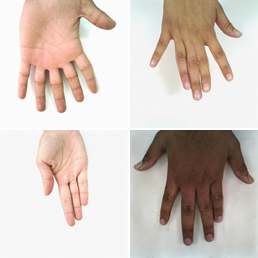} \\[1pt]
    \tcell{\small clean} & \tcell{\small poor inlier} & \tcell{\small hallucinated} &
    \tcell{\small clean} & \tcell{\small poor inlier} & \tcell{\small hallucinated} \\
  \end{tabular}
          \caption{\textbf{Poor inliers and hallucinations.} Rendering quality and semantic
correctness are independent. A poor inlier satisfies the semantic properties of the target distribution but is rendered badly.
A hallucination violates a semantic property of the target and can be either a degenerate sample with
no content (hallucinated, left) or a flawlessly rendered one (hallucinated, right). Standard metrics conflate the two failures and can even reward hallucinations.}
  \label{fig:teaser}
\end{figure}

Unconditional generative image models have a standard of their own: the semantics of the target distribution they aim to learn. A sample can fail in two ways, only one of which violates this standard. It can deviate from these semantics, or it can respect them but be rendered badly. These failures need different remedies, yet current practice scores both with the same quantity and reports them as a single number. We separate them
(Figure~\ref{fig:teaser}). A \emph{poor inlier} keeps the properties that define membership
in the target distribution and is only rendered imperfectly, for instance with blur or distorted edges. A
\emph{hallucination} mixes attributes the target distribution keeps apart, drops one it requires, or adds
one it does not contain, and may be rendered perfectly while doing so. The remedies are not
interchangeable, and the ones that suppress the semantic failure are paid for in diversity,
whether by truncation \citep{brock2018large}, guidance \citep{ho2022classifier}, or outright
rejection \citep{aithal2024understanding}, while poor rendering is what better training and
sampling design improve at no such cost \citep{karras2022elucidating}. Acting on either
failure therefore requires knowing which one a model has. This is a question for the
evaluation, and this paper asks what the standard metrics answer.

In this paper we show that the standard metrics do not distinguish the two failures. Each reduces to a feature extractor, a score assigned to every generated sample, and an average of these scores. Even when a metric penalises hallucinations more than poor inliers, a single value is consistent with many combinations of hallucination rate and inlier quality, and a model that hallucinates more but renders better can score as well or better. We then analyse how much inlier quality a hallucination is worth to the score and identify three limits. The feature extractor may not represent the semantic deviation, the per-sample score may miss it even when it is represented, and the average dilutes it because hallucinations are rare. Averaging only the most atypical samples removes the dilution but not the first two limits. We validate our claims with both controlled experiments and trained generative models, supported by manual evaluation.

\section{Related Work}

\paragraph{Evaluating generative models.} A generated set is judged on two properties.
\emph{Fidelity} asks whether its samples resemble instances from the target distribution, and \emph{diversity} whether they cover it. The two fail independently, since a model that emits one perfect image has
full fidelity and no diversity \citep{sajjadi2018assessing}. The Fréchet Distance (FD) \citep{heusel2017gans} scores
both at once, comparing the first two moments of the generated and reference feature
distributions, so a single value cannot say which of the two a model lacks
\citep{sajjadi2018assessing}. Although metrics like the Maximum Mean Discrepancy (MMD) 
mitigate FD's rigid normality assumptions, they similarly yield a single 
aggregate distance score \citep{jayasumana2024rethinking}. Precision and Recall were introduced to separate them. The
first measures the share of generated samples that fall inside an estimate of the reference
support and the second the share of reference samples covered by the generated one
\citep{sajjadi2018assessing, kynkaanniemi2019improved}. Density and Coverage replace
the binary support test by a count of covering neighbourhoods to reduce the effect of
outliers on the estimate \citep{naeem2020reliable}. Later work makes the support estimate robust to outliers, either by keeping only statistically significant features \citep{kim2023topp} or by restricting it to a minimum-volume region of the reference \citep{alaa2022faithful}. In this paper we show that the separation stops one level too early. A fidelity metric depends on two things at once: how well the inliers are rendered and how often the model hallucinates. Depending on the hallucination, the metric ignores it, trades it against inlier quality, or even rewards it.

\paragraph{Off-target generation.} Samples that do not belong to the target are treated as a
problem to be engineered away, from two origins. One line assumes the training set is
contaminated with a fraction of out-of-distribution samples, or \emph{outliers}, and recovers the clean
distribution. Most of it makes optimal transport robust by down-weighting or
reassigning the mass the outliers contribute \citep{balaji2020robust}, absorbing the
resulting mass mismatch through the semi-dual formulation of unbalanced transport
\citep{choi2023generative}, or estimating Wasserstein distances under contamination by
duality \citep{nietert2022outlier} and median-of-means aggregation \citep{staerman2021ot};
the rest builds the robustness into the generative process itself, adapting the denoising
process to a corrupted training set \citep{dao2024high} or separating contaminant mass from
unlabelled data in a positive-unlabelled setup \citep{tian2023leveraging}. The other line assumes clean data and locates the failure in the model.
\citet{aithal2024understanding} give the one explicit definition we are aware of, calling a
sample a hallucination when it lies outside the support of the training distribution, and
attribute it to mode interpolation, the smoothed score function interpolating between nearby
training modes; the definition is stated for diffusion models and tied to that mechanism. \citet{fu2025countinghallucinationsdiffusionmodels} propose a framework for evaluating counting hallucinations in diffusion models and report an inconsistent correlation between FID and the hallucination rate; in their setup, changing the sampling settings changes the hallucination rate and inlier quality together, so the correlation cannot reveal how a metric responds to hallucinations, a response we isolate by varying the two independently.
Methods that mitigate hallucinations in diffusion models correct the sampling trajectory, by sharpening the score along
artifact directions \citep{triaridis2026mitigatingdiffusionmodelhallucinations}, modulating
attention during early denoising \citep{oorloff2025mitigatinghallucinationsdiffusionmodels},
amplifying its tangential component \citep{cho2026tag}, or detecting the steps at which the
trajectory leaves the manifold \citep{tian2025rods,
sobieski2026localintrinsicdimensionunveils}. The two origins differ but the goal of the interventions does not: reduce
the generation of samples that deviate semantically from what the model was
meant to produce. From the standpoint of evaluation, generated outliers are a specific case
of hallucinations, and we use the latter term for both. Both lines report progress using the standard metrics above. 
In this work, we show that an improved score may reflect better-rendered
inliers alongside as many or even more hallucinations, or even hallucinations
that the metric rewards.
\section{Two failures, one number}
\label{sec:section3}

In this section we show that standard metrics conflate the quality of the
inliers with how many hallucinations a model produces. Trading one against
the other traces curves of constant metric value, and the slope of these
curves, the exchange rate between the two failures, determines whether a
metric tracks hallucinations, inlier quality, or both.

\subsection{Metrics embed, score and aggregate}
\label{sec:three-stages}

Suppose we had to build a metric. We are looking for generated samples that deviate
from a normality only the reference set defines, and we expect them to be rare. The
standard instrument is anomaly detection \citep{nassif2021machine}: fit a model of normality on the
reference data, score each new sample by how far it departs, and summarise the
scores. That is three choices. For generated images $x \sim P_g$, a feature extractor $\phi$ maps each
image to a representation $z = \phi(x)$, whose distribution we denote
$\mathcal{Z}_{P_g}$; applied to reference images $x \sim P_r$, it yields
$\mathcal{Z}_{P_r}$. A scorer $A$, fitted on $\mathcal{Z}_{P_r}$, assigns
each generated sample a scalar $s(x) = A(z)$, larger meaning more
anomalous, and a statistic $T$ reduces the distribution of these scores,
$\mathcal{S}_{P_g}$, to one number:
\begin{equation}
  M(P_g) \;=\; T\big[\mathcal{S}_{P_g}\big].
  \label{eq:form}
\end{equation}

Standard metrics already follow this recipe, which lets us analyse them under one formulation. Precision, Density, FD and MMD all take $T$ to be the mean and differ only in $A$. Precision scores a sample by whether it falls outside the reference support estimated from $k$-nearest-neighbour balls, and Density by how many of these balls cover it, so both coarsen the neighbourhood geometry a $k$-nearest-neighbour scorer reads directly. FD scores a sample by its squared distance to the reference centroid and MMD by its negative mean kernel similarity to the reference. FD and MMD also add a term in Equation~\ref{eq:form} that depends on the spread of the generated distribution, tracking diversity. We omit this term because hallucinations and poor inliers are fidelity failures: both are properties of the samples a model generates, not of the ones it fails to generate. Any response of this diversity term to them would credit a fidelity failure as diversity, so omitting it discards no signal that should be attributed to them. We still report Recall and Coverage, which measure diversity, to expose such cases. The reductions are in Appendix~\ref{app:instantiations}. 

\subsection{A metric value is a curve, and its slope is the exchange rate}
\label{sec:scores_are_curves}

We model the generated distribution as a mixture of an inlier component $P_\delta$ and a hallucination component $Q$,
\begin{equation}
  P_g \;=\; (1 - \alpha)\, P_\delta \;+\; \alpha\, Q .
  \label{eq:mixture}
\end{equation}
As defined, the split between components is by semantics alone, so the inlier component holds every sample that
keeps the defining properties of the target intact, whether it is rendered flawlessly or
badly. The level $\delta$ indexes a family of corruptions induced in the distribution, ordered so that larger $\delta$ renders
worse on average, with $P_0 = P_r$. It is not a per-sample quantity, and samples of $P_\delta$ vary in how well
they render, some of them perfectly. The weight $\alpha$ is the fraction of hallucinations in the generated distribution. The two parameters vary independently. With $T$ the mean, Equation~\ref{eq:form} is the expected score of a generated sample, and an expectation is linear in the distribution, so Equation~\ref{eq:mixture} carries through $\phi$ and $A$ unchanged. Writing $m(\delta) = \E_{\mathcal{S}_{P_\delta}}[s]$ for the mean score of the inliers degraded to level $\delta$ and $m_Q = \E_{\mathcal{S}_{Q}}[s]$ for the mean score of the hallucinations, the metric of the mixture is
\begin{equation}
  M(\alpha, \delta) \;=\; (1 - \alpha)\, m(\delta) \;+\; \alpha\, m_Q .
  \label{eq:blend}
\end{equation}
Hallucination shifts weight between the two means, and degradation moves one of them. The hallucination component does not depend on $\delta$,
so $m_Q$ is a constant. The inlier mean $m(\delta)$ is a function of $\delta$, and we
assume throughout that it is continuous, strictly increasing and differentiable in
$\delta$ with $m'(\delta) > 0$, so degrading the inliers raises their mean score. Both parameters enter Equation~\ref{eq:blend}, so a value of $M$ can be reached in more than one way. Proposition~\ref{prop:contour} makes this precise for the case in which the metric penalises hallucinations more than degraded inliers.

\begin{proposition}
\label{prop:contour}
Assume $m$ is continuous and strictly increasing, and $m_Q > m(\delta)$ on an interval of
levels $\delta$. Then on that interval $M$ is strictly increasing in $\delta$ for every
$\alpha < 1$ and strictly increasing in $\alpha$ for every $\delta$, and each attainable value
$M^{*}$ is taken at exactly one $\delta$ for each $\alpha$. The level set
$\{(\alpha, \delta) : M(\alpha, \delta) = M^{*}\}$ is therefore the graph of a
continuous, strictly decreasing function of $\alpha$.
\end{proposition}

A given score is
therefore produced not by a single pair $(\alpha, \delta)$ but by a curve of pairs, along which more hallucinations are compensated by less
degradation. The score alone cannot tell these pairs apart, and how much this
matters depends on the shape of the curve. With $\alpha$ on the horizontal axis and $\delta$ on the vertical axis, as in all figures in \S\ref{sec:experiments}, vertical curves have constant $\alpha$, so the metric tracks hallucinations alone at any rendering quality. Horizontal curves have constant $\delta$, so the metric tracks degradation alone and says nothing about hallucinations. Between the two, the metric mixes both failures, and the slope of the curves tells us at what rate. We call this slope the \emph{exchange rate} $\rho$.
Differentiating Equation~\ref{eq:blend} implicitly along a level set gives
\begin{equation}
  \rho \;=\; \left. \frac{d\delta}{d\alpha} \right|_{M}
  \;=\; -\,\frac{\partial M / \partial \alpha}{\partial M / \partial \delta}
  \;=\; -\,\frac{\Delta(\delta)}{(1 - \alpha)\, m'(\delta)},
  \qquad
  \Delta(\delta) = m_Q - m(\delta).
  \label{eq:partials}
\end{equation}
The exchange rate is the change in degradation that keeps the metric fixed per unit increase in the fraction of hallucinations. It is the ratio of two quantities, the \textit{gap} $\Delta$
between the mean scores of hallucinations and inliers, and the \textit{drift} $m'$, the rate
at which degradation raises the inliers' mean score. Under
Proposition~\ref{prop:contour} both are positive, so $\rho < 0$. More hallucinations are paid for with less degradation, and the more negative $\rho$, the steeper the
trade. As $\rho \to -\infty$ the contours become vertical, and the score tracks
hallucinations alone and penalises them. As
$\rho \to 0^{-}$ the contours flatten, and the score tracks degradation alone while
saying almost nothing about how often the model hallucinates.

The interval of levels $\delta$ on which Proposition~\ref{prop:contour} holds is decided by the gap
at $\delta = 0$. Writing
\begin{equation}
  \Delta(\delta) \;=\; \Delta(0) \;-\; \bigl(m(\delta) - m(0)\bigr),
  \label{eq:gap-split}
\end{equation}
the gap is the separation $\Delta(0)$ between hallucinations and \emph{clean
inliers} (the undegraded component $P_0 = P_r$) minus the drift the inliers
have accumulated since $\delta = 0$. The drift
is positive, so the gap only shrinks. Starting from $\Delta(0) > 0$, it stays positive until
the accumulated drift has used up $\Delta(0)$, at the level $\delta^{*}$ where degraded
inliers score exactly as high as hallucinations, $m(\delta^{*}) = m_Q$. The interval is therefore $[0, \delta^{*})$. When the extractor separates hallucinations
well, $\delta^{*}$ is large and corresponds to severe inlier degradation. When it barely
separates them, $\delta^{*}$ is small and mild inlier degradation is enough to reach it. At $\delta^{*}$ the two
components have the same mean score, so mixing them leaves the score unchanged,
$\rho = 0$, and the contour is the horizontal line $\delta = \delta^{*}$. Above
$\delta^{*}$ hallucinations score lower than the degraded inliers, so $\Delta < 0$
and $\rho > 0$. The contour rises, and adding hallucinations improves the score. As
$\rho \to +\infty$ the contour is again vertical and the score again tracks
hallucinations alone, but now rewards them. Both vertical limits decouple the two failures and track hallucinations alone, but
with opposite effects. As $\rho \to -\infty$ adding hallucinations worsens the
score, and as $\rho \to +\infty$ it improves it. Papers that report a better score as evidence of fewer hallucinations
implicitly assume $\rho$ is large and negative, an assumption that nothing
in Equation~\ref{eq:form} guarantees.
\section{What the extractor permits}
\label{sec:extractor}

Section~\ref{sec:scores_are_curves} reduced the exchange rate to two quantities of the score
distribution, the gap $\Delta(\delta)$ and the drift $m'(\delta)$. The sign of the gap decides
whether the metric penalises or rewards hallucinations, and its ratio to the drift decides how
steeply. Both are computed from means of $A$ over feature distributions, and $A$ sees nothing
else, so the extractor limits them before any scorer is chosen.

\begin{proposition}
\label{prop:ceilings}
Let $A$ be bounded and normalized to unit range, $\sup A - \inf A = 1$, which
leaves $\rho$ unchanged, and let
$\mathrm{TV}(\mu_1, \mu_2) = \sup_B |\mu_1(B) - \mu_2(B)|$ be the total variation
distance between probability distributions $\mu_1, \mu_2$ on feature space, the
supremum running over regions $B$ of it. Then for every such $A$,
\begin{equation}
\bigl|\Delta(\delta)\bigr| \;\le\; \mathrm{TV}\!\left(\mathcal{Z}_Q, \mathcal{Z}_{P_\delta}\right) \;=\; G(\delta),
\qquad
m'(\delta) \;\le\; \limsup_{\delta' \to \delta}
\frac{\mathrm{TV}\!\left(\mathcal{Z}_{P_{\delta'}}, \mathcal{Z}_{P_\delta}\right)}{|\delta' - \delta|}
\;=\; D(\delta).
\label{eq:ceilings}
\end{equation}
\end{proposition}

The proof is in Appendix~\ref{app:proof-prop2}. Total variation is the most two distributions
can disagree about the probability of any region, zero when they coincide and one when they
do not overlap. It is taken here between feature distributions, so neither ceiling mentions
$A$. With the generator fixed, both are properties of the extractor alone. When $G(0)$ is small and $D$ is not, the gap is forced toward zero at the clean inliers while the drift is free to be large. Since $|\Delta(0)| \le G(0)$, every scorer whose drift is well above $G(0)$ reaches $\delta^{*}$ after little degradation and rewards hallucinations from there on. Hallucinations cannot be detected from a representation that does not carry them, whatever the scorer is fitted on and however the scores are aggregated. This is the one case in which rewarding hallucinations after little degradation can safely be attributed to the extractor (\S\ref{sec:ceilings-measured}). When both are
large the representation precludes nothing, and flat contours are not the extractor's doing.
Hallucinations can sit far from the inlier component, and a small increase in $\delta$ can
already move that component appreciably in feature space. The discriminative signal is there, and whether it steepens the contour depends on the two
later choices. A scorer fitted on $P_r$ can miss a gap the features carry
(\S\ref{sec:ceilings-measured}), and a mean can dilute a gap the scorer finds
(\S\ref{sec:aggregation}). When $G(0)$ is large and $D$ is small the extractor has done
everything it can. A gap is permitted and degradation cannot move the inlier mean score quickly, so a
scorer that finds a positive gap keeps it up to a large $\delta^{*}$ and can get a steep contour
that penalises hallucinations. When both are small the extractor sees neither failure.
Hallucinations and poor inliers land where clean inliers do, so no scorer responds to either
parameter and the metric is near constant over the plane.

\section{Experiments}
\label{sec:experiments}

We first verify the analysis of Sections~\ref{sec:section3} and~\ref{sec:extractor} on a controlled pool in which hallucinations and inlier degradation are set by construction. \S\ref{sec:contours} experimentally demonstrates that the standard metrics exhibit all three regimes discussed in \S\ref{sec:scores_are_curves}, namely $\rho > 0$, $\rho < 0$, and $\rho \approx 0$. \S\ref{sec:ceilings-measured} separates a representation that does not carry the hallucinations from a scorer that does not read them, and \S\ref{sec:aggregation} shows that in the regime of Proposition~\ref{prop:contour}, when the scorer ranks hallucinations above the inliers, replacing the mean with a tail statistic removes the trade-off. The same effects appear on real outputs, where nothing is set by construction. \S\ref{sec:hands} shows that standard extractors represent a degenerate failure distinguishably but carry no information about a well-rendered semantic hallucination. \S\ref{sec:ranking_inversion} applies the tail statistic of \S\ref{sec:aggregation} to three models and finds that it inverts the ranking the standard metrics give: the model with the stronger inlier component is the one that hallucinates the most. We report FD, MMD, Precision, Density, Recall and Coverage, each computed in the feature spaces of InceptionV3 \citep{szegedy2016rethinking}, CLIP \citep{radford2021learning} and DINOv2 \citep{oquab2023dinov2}.

\subsection{Controlled Experiments}
\label{sec:ce}

In the following experiments, we construct the generated distribution according to the mixture defined in Equation~\ref{eq:mixture}. The inlier component $P_\delta$ is formed by drawing samples from a clean dataset and applying an elastic distortion \citep{simard2003best} of severity $\delta$. The hallucination component $Q$ is populated with samples from another dataset, or from the same dataset with different attributes, to mimic both severe and slight semantic deviations from the target distribution. We mix these components using a fraction $\alpha$, representing the proportion of hallucinations in the generated set. Severe hallucinations are represented by \texttt{faces} (injecting animal faces into human faces) and \texttt{scenes} (injecting bedrooms into churches). Slight hallucinations use attribute-based subsets, such as \texttt{bald} (where inliers are men with hair and hallucinations are bald men, representing the removal of a feature the model always observed) and \texttt{glasses} (where inliers lack glasses and hallucinations wear them, representing the addition of a never-before-seen attribute). We also include a compositional \texttt{shapes} scenario that tests counting hallucinations, where inliers render 2, 4, or 6 colored objects while hallucinations render 3 or 5 objects. Finally, the reference set $P_r$ consists of clean inliers corresponding to $P_\delta$ at $\delta = 0$, sampled disjointly from the same underlying dataset. Appendix~\ref{app:controlled} provides further experimental details and
examples, and repeats the measurement under three further degradations of inlier
quality, namely additive Gaussian noise, Gaussian blur, and JPEG compression,
each standing in for a different rendering error. There we measure how far each
degradation moves the embeddings of the three extractors, compare the
exchange rates across the four degradations, and report them for two recently
proposed metrics beyond the standard ones.

\subsubsection{Contours and steepness}
\label{sec:contours}

\begin{figure}[htbp]
    \centering
    \includegraphics[width=\textwidth]{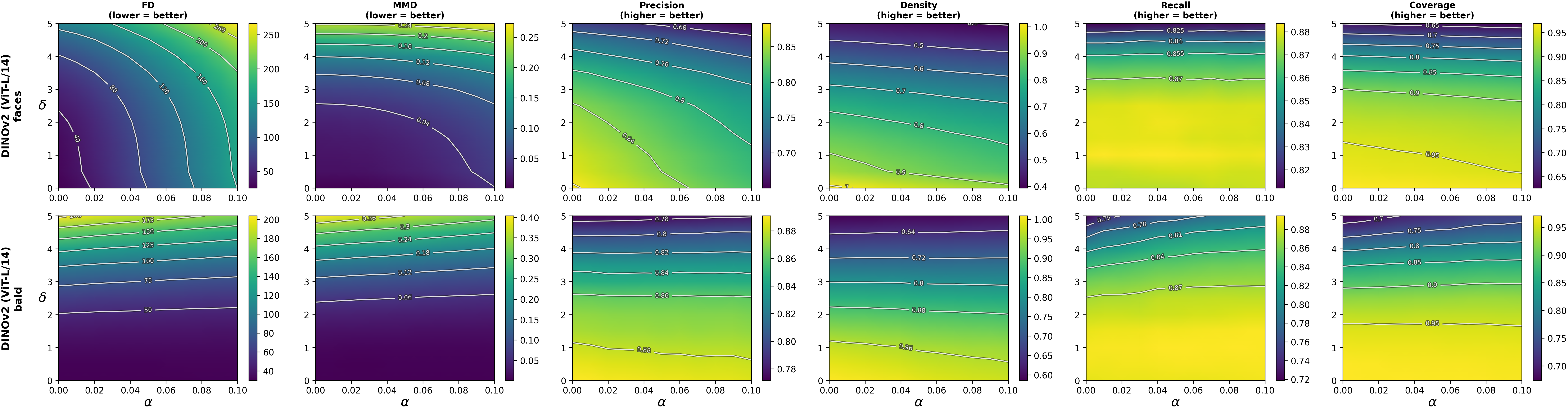}
\caption{Standard metrics over the $(\alpha,\delta)$ grid in DINOv2 space for
\texttt{faces} (top) and \texttt{bald} (bottom). In \texttt{faces} the
failures trade off; in \texttt{bald} the metrics react only to inlier
degradation.}
\label{fig:contours}
\end{figure}

We evaluate the metrics over a grid of hallucination fractions $\alpha$ and degradation severities $\delta$. At each grid point we build one pseudo-generated set $P_g(\alpha,\delta)$ and evaluate its embeddings against a single, fixed reference set $P_r$. Each metric thus becomes a surface over the $(\alpha,\delta)$ plane, whose level sets are the contours of \S\ref{sec:scores_are_curves}. Figure~\ref{fig:contours} shows these surfaces in DINOv2 space for a severe (\texttt{faces}) and a slight (\texttt{bald}) hallucination scenario. On \texttt{faces} the contours fall across the grid, the case
Proposition~\ref{prop:contour} describes, where a model with more hallucinations
and less inlier degradation scores the same as one with fewer hallucinations and more inlier
degradation. On \texttt{bald} they flatten and the metric tracks inlier degradation almost alone, whatever the fraction of hallucinations.

\begin{figure}[h]
    \centering
\includegraphics[width=\textwidth]{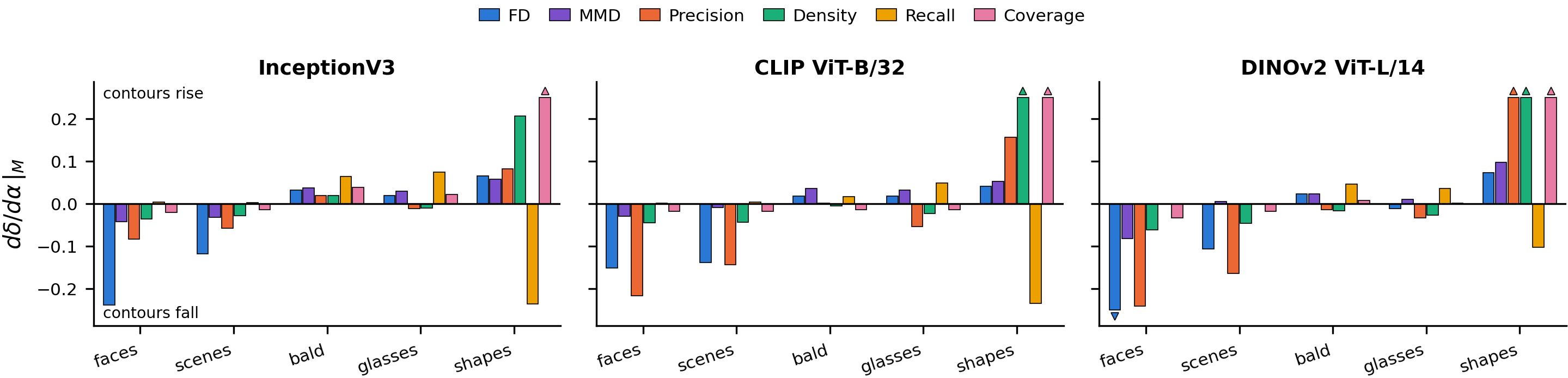}
\caption{Median $\rho$ per scenario, metric and extractor. $\rho<0$: failures trade
off; $\rho>0$: hallucinations improve the metric; $\rho\approx0$: only
inlier degradation registers.}
\label{fig:exchange}
\end{figure}

Figure~\ref{fig:exchange} reduces each $(\alpha,\delta)$ sweep to a single
number. Every bar corresponds to one metric in one feature space on one scenario, summarised
by the median $\rho$ estimated by finite differences over the grid.

 On \texttt{faces} and \texttt{scenes} degradation does not close the gap
$\Delta$ within the tested range, so $\delta^{*}$ lies beyond it and
$\rho < 0$ throughout, which is the regime Proposition~\ref{prop:contour} describes. The
metrics agree on direction here and disagree on depth, with FD and Precision the
deepest and MMD and Density much shallower. On \texttt{bald} and \texttt{glasses} the gap $\Delta$ stays near zero across the grid, so every cell behaves as at $\delta^{*}$, where hallucinations and inliers score alike, $\rho \approx 0$, and the metrics track inlier degradation alone. On \texttt{shapes} even the mildest degradation already takes the inliers past
$\delta^{*}$, so throughout the grid the hallucinations score below the degraded
inliers and $\rho > 0$. Precision and Density gain the most from hallucinations,
FD and MMD the least. Recall and Coverage behave as \S\ref{sec:section3} predicts on \texttt{faces},
\texttt{scenes}, \texttt{bald} and \texttt{glasses}. Hallucinations are a
fidelity failure. So long as they fall outside the reference, adding them does
not change whether it is covered, so $\rho$ stays near zero for both.
Figure~\ref{fig:contours} shows this on \texttt{faces}, where their contours
stay horizontal while the fidelity metrics run diagonally, and their surfaces
stay high over the grid, since inlier degradation leaves the reference modes covered.
\texttt{shapes} is the exception, because there the hallucinations do not fall
outside the reference at all. They cover it themselves, while degradation stops
everything else from covering it. Coverage counts any sample landing near the
reference, so hallucinations only add to it and $\rho$ turns positive, meaning
degradation must be added to hold the score fixed. Recall asks the reverse,
where more hallucinations make each one count for less, so $\rho$ turns negative
and degradation must be removed instead.

\subsubsection{Measuring the ceilings}
\label{sec:ceilings-measured}
 Proposition~\ref{prop:ceilings} bounds both quantities determining $\rho$, with ceilings that are properties of the feature extractor alone. By examining those, we can diagnose whether the invariance or rewarding of hallucinations can be attributed to the feature extractor and not to the scorer or the statistic. Both ceilings are Total Variation distances (\S\ref{sec:extractor}). $G(0)$, between hallucinations and clean inliers, bounds the separation $\Delta(0)$, and since the gap only shrinks with $\delta$, also every positive gap. $D$, between inliers at consecutive degradation levels, bounds the drift. Total Variation
is a supremum over regions of feature space, which we estimate as follows. For
$G(0)$, we randomly split the hallucinations and the clean inliers into two equal
parts. On the first part we train a logistic regression to tell them apart; each
threshold on its output defines a region. On the second part, we compute for each threshold the fraction of hallucinations inside its region minus the fraction of clean inliers inside it, and report the largest value over thresholds, averaged over three random splits. A value of 0.5, for example, means that the best region contains 50 percentage points more of all hallucinations than of all clean inliers, such as 70\% against 20\%, with 1 for complete separation and 0 for none. Since we only search regions a linear classifier can draw, the estimate is a lower bound on the true Total Variation. $D$ is estimated the same way between inliers at consecutive degradation levels, divided by the spacing between the levels, and we report the median over levels. Table~\ref{tab:ceilings} reports both.

\begin{table}[h]
\caption{Gap ceiling $G(0)$ and drift ceiling $D$ per scenario and feature extractor.}
\label{tab:ceilings}
\centering
\small
\setlength{\tabcolsep}{8pt}
\begin{tabular}{lrrrrrr}
 & \multicolumn{2}{c}{\shortstack{Inception\\V3}}
 & \multicolumn{2}{c}{\shortstack{CLIP\\ViT-B/32}}
 & \multicolumn{2}{c}{\shortstack{DINOv2\\ViT-L/14}} \\

 & $G(0)$ & $D$ & $G(0)$ & $D$ & $G(0)$ & $D$ \\
\hline
\texttt{faces}   & 1.00 & 0.19 & 1.00 & 0.22 & 1.00 & 0.23 \\
\texttt{scenes}  & 1.00 & 0.24 & 1.00 & 0.30 & 1.00 & 0.18 \\
\texttt{bald}    & 0.69 & 0.20 & 0.88 & 0.22 & 0.67 & 0.21 \\
\texttt{glasses} & 0.71 & 0.25 & 0.97 & 0.30 & 0.91 & 0.21 \\
\texttt{shapes}  & 0.19 & 0.87 & 0.36 & 0.77 & 0.30 & 0.83 \\
\hline
\end{tabular}
\end{table}

The ceilings tell, for the three regimes of Figure~\ref{fig:exchange}, whether a failure lies with the extractor or with the scorer. On \texttt{faces} and
\texttt{scenes} the features separate hallucinations from clean inliers
completely ($G(0)=1$), and stay that way across the sweep, so the metrics react to both failures and the contours are
diagonal. On \texttt{bald} and \texttt{glasses} the separation is smaller but
still substantial ($G(0)$ between 0.67 and 0.97), with drift ceilings
comparable to \texttt{faces} and \texttt{scenes}. The information is in the
features, yet the metrics barely react to hallucinations and the contours are
horizontal: this is a failure of the scorer, not of the extractor. On \texttt{shapes} the best region we find separates hallucinations from clean inliers by no more than 0.36, while the drift ceiling is three to four times that of any other scenario. Whatever the scorer, the gap it can find is small, and a little degradation is enough to make inliers look as anomalous as hallucinations. This
is a property of the extractor, and no scorer can recover it.

\subsubsection{Aggregation}
\label{sec:aggregation}

\begin{figure}[h]
    \centering
    \includegraphics[width=\textwidth]{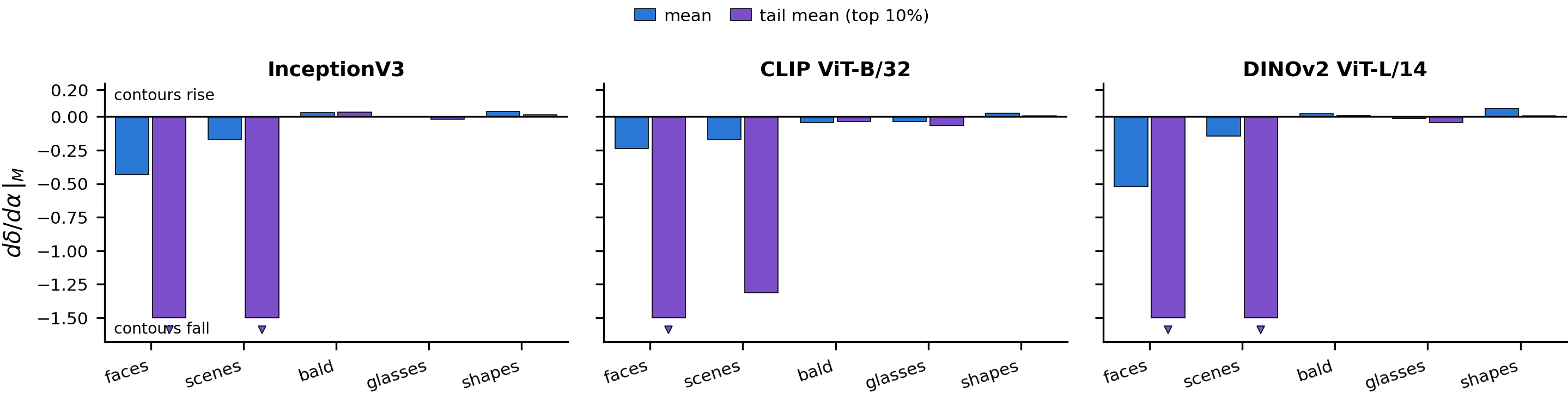}
\caption{The exchange rate of Figure~\ref{fig:exchange} under mean and tail-mean
pooling of $A_{knn}$, at $\tau = 0.10$.}
\label{fig:agg-exchange}
\end{figure}

We have seen that the extractor or the scorer can hide hallucinations, or even reward them. Even when neither does, the metric value remains underdetermined (Proposition~\ref{prop:contour}), and the mean dilutes the rare hallucinations by giving each the same weight as an inlier. A statistic that reads only the top of the score distribution avoids this. If the scorer ranks the hallucinations above the degraded inliers and $\alpha \leq \tau$, the top $\tau$ fraction of scores holds every hallucination and only the worst inliers, so its mean weighs each hallucination $1/\tau$ times more than the full mean does and the contours steepen. We test this with $A_{knn}$, which scores a generated sample by its mean distance to its $k = 5$ nearest reference samples in feature space, and pool the scores by their mean or by the mean of the top $\tau = 0.10$ fraction. On \texttt{faces} and \texttt{scenes} $A_{knn}$ separates hallucinations from clean inliers almost perfectly (AUROC $\geq 0.99$), and the contours steepen towards vertical in every feature space (Figure~\ref{fig:agg-exchange}). On \texttt{bald}, \texttt{glasses} and \texttt{shapes} its AUROC is around $0.5$, so $\rho \approx 0$ under both poolings and the metric tracks degradation only. On \texttt{bald} and \texttt{glasses} the features separate the hallucinations (Table~\ref{tab:ceilings}) but $A_{knn}$ does not, a failure of the scorer. On \texttt{shapes} the standard metrics give $\rho > 0$ (Figure~\ref{fig:exchange}), since once degradation moves the inliers outside the reference data, further degradation barely changes these metrics while each hallucination, which still resembles the reference, improves them. $A_{knn}$ instead keeps growing with degradation, so degradation dominates. Appendix~\ref{app:tail-fraction} shows the full surfaces for \texttt{faces} and \texttt{bald} and the effect of $\tau$, including the loss of sensitivity once $\alpha > \tau$.

\subsection{Real Generative Models}

In the controlled pool, $\alpha$ and $\delta$ are set by construction. On real generators neither is known, and we ask whether the same effects appear. \S\ref{sec:hands} tests whether the extractors represent a known hallucination, and \S\ref{sec:ranking_inversion} compares the tail statistic with the standard metrics across three models.

\subsubsection{Perfectly rendered hallucinations go unnoticed}
\label{sec:hands}
\citet{aithal2024understanding} report that diffusion models trained on 11k Hands \citep{afifi201911k} generate hands with the wrong number of fingers, which they attribute to mode interpolation. We follow their setup and train an ADM \citep{nichol2021improved} on this dataset. We then manually label 225 generated samples into three classes: correct hands (1), hands with a wrong finger count (2), and samples that are not hands at all (3). This gives two ranking tasks with known ground truth, which let us ask whether each failure is carried by the representation and whether a scorer fitted on the reference finds it. The first ranks wrong finger counts against correct hands (\textit{2v1}), a hallucination rendered as well as the inliers. The second ranks non-hands against correct hands (\textit{3v1}), a degenerate failure.

\begin{table}[h]
\caption{AP for ranking wrong finger counts (2v1) and non-hands (3v1) against correct hands.}
\label{tab:ad-ranking}
\centering
\small
\begin{tabular}{llrrrrrr}
 & & \multicolumn{2}{c}{InceptionV3} & \multicolumn{2}{c}{CLIP ViT-B/32} & \multicolumn{2}{c}{DINOv2 ViT-L/14} \\
 &  & AP$_{2\text{v}1}$ & AP$_{3\text{v}1}$ & AP$_{2\text{v}1}$ & AP$_{3\text{v}1}$ & AP$_{2\text{v}1}$ & AP$_{3\text{v}1}$ \\
\hline
\multicolumn{2}{l}{\it Random (prevalence)} & 0.125 & 0.279 & 0.125 & 0.279 & 0.125 & 0.279 \\
\hline
\multicolumn{2}{l}{$k$NN} & 0.154 & \textbf{0.989} & 0.152 & 0.995 & \textbf{0.169} & \textbf{0.991} \\
\multicolumn{2}{l}{Mahalanobis} & 0.145 & 0.940 & 0.136 & 0.995 & 0.161 & 0.981 \\
\multicolumn{2}{l}{LOF \citep{breunig2000lof}} & 0.142 & 0.971 & 0.133 & \textbf{0.996} & 0.162 & 0.936 \\
\multicolumn{2}{l}{IForest \citep{liu2008isolation}} & \textbf{0.158} & 0.803 & \textbf{0.154} & 0.992 & 0.148 & 0.963 \\
\multicolumn{2}{l}{OCSVM \citep{scholkopf2001estimating}} & 0.146 & 0.917 & 0.148 & 0.995 & 0.148 & 0.983 \\
\multicolumn{2}{l}{PCA recon.} & 0.142 & 0.939 & 0.138 & \textbf{0.996} & 0.155 & 0.984 \\
\multicolumn{2}{l}{ECOD \citep{li2022ecod}} & \textbf{0.158} & 0.867 & 0.150 & 0.993 & 0.143 & 0.970 \\
\multicolumn{2}{l}{COPOD \citep{li2020copod}} & 0.157 & 0.783 & 0.153 & 0.993 & 0.136 & 0.975 \\
\hline
\multicolumn{2}{l}{Supervised Probe} & 0.202 & 0.992 & 0.174 & 0.996 & 0.296 & 0.992 \\
\hline
\end{tabular}
\end{table}

For each task we rank the samples with eight anomaly detectors fitted on the reference embeddings alone, as the scorer of a metric is, and report average precision (AP) in Table~\ref{tab:ad-ranking}. Two rows bound the detectors. A random ordering gives the floor, since its AP equals the share of the positive class, and a supervised probe (logistic regression, 5-fold cross-validation on the labels) gives a ceiling on what the representation carries. On \textit{2v1} the probe reaches $0.20$ in Inception and $0.17$ in CLIP against a floor of $0.125$, so these representations carry little of the finger count, as on \texttt{shapes}. DINOv2 carries clearly more, with a ceiling of $0.30$, yet the best detector, $A_{knn}$, reaches only $0.17$ and closes about a quarter of the gap between floor and ceiling. The signal is in the features but no detector finds it, as on \texttt{bald} and \texttt{glasses}. On \textit{3v1}, by contrast, the task is easy. Every detector finds the non-hands in every space, with AP of at least $0.78$ against a floor of $0.28$, and $A_{knn}$ reaches $0.99$. As in the controlled experiments, severe hallucinations are readily distinguished, while a slight semantic deviation in an otherwise well-rendered sample goes unnoticed.

\subsubsection{Ranking inversion}
\label{sec:ranking_inversion}

\S\ref{sec:hands} showed that detectors fitted on the reference find degenerate samples but miss a well-rendered hallucination. \S\ref{sec:aggregation} showed that when the scorer ranks hallucinations above the inliers, averaging only the top of the score distribution decouples hallucination from inlier degradation. On real generators, such a tail statistic should therefore at least read the most degenerate samples, and may rank models differently from the standard metrics. We score three models trained on CelebA-HQ against one reference set: StyleGAN2 \citep{karras2020analyzing}, DDPM \citep{ho2020denoising} and LDM \citep{rombach2022high}. Next to the standard metrics we report the mean of the top $1\%$ of $A_{knn}$ scores, and Table~\ref{tab:zoo-ranks} gives each model's rank under every metric.

\begin{table}[h]
\caption{Rank of each generator under each metric (1 = best), within each feature extractor. Tail$_{0.01}$ is the mean of the top $1\%$ of $A_{knn}$ scores. Raw scores in Appendix~\ref{app:ranking}, Table~\ref{tab:zoo-scores}.}
\label{tab:zoo-ranks}
\begin{center}
\footnotesize
\setlength{\tabcolsep}{3pt}
\begin{tabular*}{\textwidth}{@{\extracolsep{\fill}}lrrrrrrr}
\multicolumn{1}{c}{\bf Model} &\multicolumn{1}{c}{\bf FD} &\multicolumn{1}{c}{\bf MMD} &\multicolumn{1}{c}{\bf Precision} &\multicolumn{1}{c}{\bf Density} &\multicolumn{1}{c}{\bf Recall} &\multicolumn{1}{c}{\bf Coverage} &\multicolumn{1}{c}{\bf Tail$_{0.01}$}
\\ \hline \\
\multicolumn{8}{l}{\bf InceptionV3} \\
StyleGAN2 & 1 & 1 & 1 & 1 & 2 & 1 & 2 \\
DDPM & 3 & 3 & 3 & 3 & 3 & 3 & 1 \\
LDM & 2 & 2 & 2 & 2 & 1 & 2 & 3 \\
\hline
\multicolumn{8}{l}{\bf CLIP ViT-B/32} \\
StyleGAN2 & 1 & 1 & 1 & 1 & 3 & 1 & 3 \\
DDPM & 2 & 3 & 3 & 3 & 2 & 3 & 1 \\
LDM & 3 & 2 & 2 & 2 & 1 & 2 & 2 \\
\hline
\multicolumn{8}{l}{\bf DINOv2 ViT-L/14} \\
StyleGAN2 & 1 & 1 & 1 & 1 & 3 & 1 & 3 \\
DDPM & 2 & 2 & 2 & 3 & 1 & 2 & 1 \\
LDM & 3 & 3 & 3 & 2 & 2 & 3 & 2 \\
\hline
\end{tabular*}
\end{center}
\end{table}

The tail ranks the models differently. FD, MMD, Precision, Density and Coverage place StyleGAN2 ahead of both diffusion models in every feature space, while the tail places it behind DDPM, and in CLIP and DINOv2 also behind LDM. To test which ordering is right, three annotators rated the top $1\%$ of samples of each model under $A_{knn}$ in DINOv2 space, on a four-point scale from 1, a face a real photograph could show, to 4, no person at all. Agreement is substantial, with Krippendorff's $\alpha_K = 0.71$ and mean pairwise Cohen's $\kappa = 0.76$ over all rated samples. All three annotators order the models by mean rating as DDPM, then LDM, then StyleGAN2, the ordering the tail gives in CLIP and DINOv2, and place last the model the standard metrics place first. In Appendix~\ref{app:ranking} we provide details about the models and the annotation guidelines, and show samples from the top and the median of each model's ranking. The disagreement is the trade of Proposition~\ref{prop:contour}. The worst samples of StyleGAN2 are mostly not faces, a degenerate failure the extractors separate well (\S\ref{sec:hands}), so the standard metrics penalise them and the proposition applies. The annotations show that StyleGAN2 has the largest $\alpha$ of the three models. Since the standard metrics still rank it first, its inliers must be degraded less, and its median samples are indeed visibly better than those of the diffusion models (Appendix~\ref{app:ranking}, Figure~\ref{fig:tails-extremes}). The standard metrics pay for the extra hallucinations with better inliers and rank StyleGAN2 first, while the tail reads these degenerate hallucinations and ranks it lower.

\section{Implications for Metric Design}

Our findings suggest that generative image models should be evaluated along three axes rather than two: the hallucination rate, whether the generated samples respect the semantics of the target distribution; the quality of the inliers, how well the samples that do respect them are rendered; and diversity, whether the inliers cover the reference. The standard metrics separate diversity from fidelity but merge the first two, so the separation that Precision and Recall introduced stops one level too early. Since a single value cannot identify both the hallucination rate and inlier quality (Proposition~\ref{prop:contour}), each axis needs its own measurement, and a metric that discriminates between the failure modes should meet four requirements.

First, it should measure the hallucination rate in a representation that responds to semantic deviations much more than to rendering errors, that is, one with a large gap ceiling $G(0)$ and a small drift ceiling $D$ (Proposition~\ref{prop:ceilings}). Both ceilings can be estimated before any scorer is chosen, so candidate representations can be compared directly. Current extractors meet this requirement only in part. A metric follows hallucinations mostly with DINOv2, the extractor least sensitive to all four degradations (Appendix~\ref{app:degradations}), yet even DINOv2 carries little information about a wrong number of fingers or objects (\S\ref{sec:hands}, \S\ref{sec:ceilings-measured}), and whether any fixed foundation model represents the relevant semantics across domains remains open. Second, it should measure inlier quality in a separate representation that retains low-level pixel information, since the insensitivity that serves the first axis limits what a representation can say about rendering. InceptionV3, which moves furthest under noise, blur and compression (Appendix~\ref{app:degradations}), suits this axis better than the first. Diversity should likewise be measured on the inliers alone, since hallucinations that land near the reference can count as coverage (\S\ref{sec:contours}). Both measurements therefore depend on first telling inliers from hallucinations, so errors in the first axis propagate to the other two. Third, its scorer should detect hallucinations without ever seeing one, and its statistic should not dilute them. Only the reference set is available and hallucinations can take any form, so scoring is a problem of unsupervised anomaly detection, and one that can fail on its own: on \texttt{bald} and \texttt{glasses} the features separate the hallucinations, yet the scorers behind the standard metrics do not (\S\ref{sec:ceilings-measured}). The aggregation is the part our analysis already resolves: once the scorer ranks hallucinations above the inliers, a tail statistic avoids the dilution (\S\ref{sec:aggregation}). Fourth, it should remain reproducible. Fine-tuning the extractor or training the scorer on the target domain could help meet the first and third requirements, but the standard metrics owe their comparability across papers to fixed pretrained extractors and deterministic scorers, and a trained metric would have to preserve it.

\section{Conclusion}
\label{sec:conclusion}

We showed that a single value of the standard metrics is consistent with many combinations of hallucination rate and inlier quality, and that their response to hallucinations is limited at three stages: the extractor may not represent them, the scorer may not read them, and the mean dilutes them. A model that hallucinates more can therefore score as well as, or better than, one that hallucinates less. We also showed that when the extractor and the scorer together rank hallucinations above the inliers, reporting a tail statistic of the score distribution decouples the hallucination rate from the quality of the inliers. Hallucinations that the extractor and the scorer do not separate from the inliers remain hidden under any aggregation, so a good score should not be read as evidence of few hallucinations.

\subsection*{AI use statement}

In this work, we used generative AI tools to implement parts of the experimental code
and to discuss our ideas and claims in order to obtain feedback on them. Additionally,
we used generative AI tools to improve the grammar and readability of the manuscript.
We did not use them to search for, summarise or cite related work. AI-generated code was
manually reviewed and tested for correctness. We take responsibility for the final
content of this work, including text, claims or artifacts produced with the aid of
generative AI.

\subsection*{Reproducibility statement}

The experimental details needed to reproduce our results are given in the appendix. The
full code, with instructions to reproduce all experiments, is available at
\url{https://github.com/asideras/underdetermined-metrics}.

\bibliography{iclr2027_conference}
\bibliographystyle{iclr2027_conference}

\appendix

\section{Evaluation metrics in the scoring form}
\label{app:instantiations}

Metrics for which a larger value is better are negated, so that $A$ is an anomaly
score throughout. An additive constant in $A$ shifts the metric by the same amount
at every $(\alpha, \delta)$, so constants below are dropped.
Write $z = \phi(x)$ for a feature vector, $\mu_r, \Sigma_r$ for the mean and
covariance of the reference features and $\mu_g, \Sigma_g$ for those of the
generated features. Precision and density both use reference neighbourhoods: for a reference feature $z_r = \phi(x_r)$, let $B(z_r)$ be the ball centred at $z_r$
whose radius is the distance from $z_r$ to its $k$-th nearest reference neighbour.

\paragraph{Precision.} With $\mathcal{R} = \bigcup_{z_r} B(z_r)$ the estimated reference support, precision is
$\E_{Z_{P_g}} \mathbf{1}[\, z \in \mathcal{R} \,]$. Larger is better, so we
negate: taking $A_{\mathrm{Prec}}(z) = \mathbf{1}[\, z \notin \mathcal{R} \,]$ gives
$-\mathrm{Precision} = \E_{Z_{P_g}}[A_{\mathrm{Prec}}] - 1$, the mean of
$A_{\mathrm{Prec}}$ up to an additive constant. The support estimate is built from
$P_r$ alone. It is binary: a sample
marginally outside the estimated support and one far outside receive the same score.

\paragraph{Density.} Density replaces the indicator by the number of covering
neighbourhoods,
$\frac{1}{k}\,\E_{Z_{P_g}} \sum_{z_r} \mathbf{1}[\, z \in B(z_r) \,]$. Negating,
\begin{equation}
  A_{\mathrm{Dens}}(z) = -\frac{1}{k} \sum_{z_r} \mathbf{1}[\, z \in B(z_r) \,],
\end{equation}
and $-\mathrm{Density} = \E_{P_g}[A_{\mathrm{Dens}}]$ exactly. Density records
severity more finely than precision, but still only through how many reference balls
overlap a point.

\paragraph{Fr\'echet Distance.}
\label{app:fd}
The Fr\'echet Distance is
\begin{equation}
    \mathrm{FD} = \|\mu_r - \mu_g\|^2 + \operatorname{Tr}\Sigma_g + \operatorname{Tr}\Sigma_r
    - 2\operatorname{Tr}\big((\Sigma_r\Sigma_g)^{1/2}\big).
\end{equation}
Take $A_{\mathrm{FD}}(z) = \|z - \mu_r\|^2$. Writing $z - \mu_r = (z - \mu_g) + (\mu_g - \mu_r)$,
\begin{equation}
    \mathbb{E}_{Z_{P_g}}\|z - \mu_r\|^2
    = \mathbb{E}_{Z_{P_g}}\|z - \mu_g\|^2
    + 2\big\langle \mathbb{E}_{Z_{P_g}}[z] - \mu_g,\, \mu_g - \mu_r \big\rangle
    + \|\mu_g - \mu_r\|^2
    = \operatorname{Tr}\Sigma_g + \|\mu_r - \mu_g\|^2,
\end{equation}
since $\mathbb{E}_{Z_{P_g}}[z] = \mu_g$ removes the cross term. Hence
\begin{equation}
    \mathrm{FD} = \mathbb{E}_{Z_{P_g}} A_{\mathrm{FD}}(z) + C(P_g),
    \qquad
    C(P_g) = \operatorname{Tr}\Sigma_r - 2\operatorname{Tr}\big((\Sigma_r\Sigma_g)^{1/2}\big).
\end{equation}
The first term is the expected score of a scorer fitted on the reference and tracks
fidelity. $C$ depends on the generated set as a whole, through $\Sigma_g$, rather than on
single samples. It falls as the generated features spread, so it penalises a concentrated
generated set, as when modes are dropped: it is the diversity term. It is not negligible:
at $P_g = P_r$ it equals minus the first term, and FD vanishes only because the two cancel.
FD therefore conflates fidelity with diversity. 

\paragraph{Maximum Mean Discrepancy.}
\label{app:mmd}
Following CMMD~\citep{jayasumana2024rethinking}, we use the squared MMD with a Gaussian
kernel $k$. Write $\kappa_g = \mathbb{E}_{z, z' \sim Z_{P_g}} k(z, z')$ and
$\kappa_r = \mathbb{E}_{z_r, z_r' \sim Z_{P_r}} k(z_r, z_r')$ for the mean similarity
between two independent generated samples and between two independent reference samples.
Then
\begin{equation}
    \mathrm{MMD}^2 = \kappa_g - 2\,\mathbb{E}_{Z_{P_g}} \mathbb{E}_{Z_{P_r}} k(z, z_r) + \kappa_r .
\end{equation}
Only the middle term is an average over single generated samples. Taking
$A_{\mathrm{MMD}}(z) = -2\,\mathbb{E}_{Z_{P_r}} k(z, z_r)$,
\begin{equation}
    \mathrm{MMD}^2 = \mathbb{E}_{Z_{P_g}} A_{\mathrm{MMD}}(z) + C(P_g),
    \qquad
    C(P_g) = \kappa_g + \kappa_r .
\end{equation}
With the Gaussian kernel, $\mathbb{E}_{Z_{P_r}} k(z, z_r)$ is, up to normalisation, a
kernel density estimate of the reference at $z$, so $A_{\mathrm{MMD}}$ is density with the
covering balls replaced by a smooth kernel.

As for FD, the first term tracks fidelity, and $C$ depends on the generated set as a
whole, through $\kappa_g$. $\kappa_g$ is largest when the generated samples are
concentrated, as when modes are dropped, so $C$ is again the diversity term, and at
$P_g = P_r$ it cancels the first term.

\paragraph{Recall and Coverage.}
Recall and Coverage measure diversity, whether the generated samples spread over the whole
reference, rather than how well each generated sample fits it. Like $C$ in FD and MMD, they
are diversity terms, so we do not write them in the form of Equation~\ref{eq:form}.

\section{Proof of Proposition 2}
\label{app:proof-prop2}

The proof relies on the variational representation of the Total Variation (TV) distance. For any two probability measures $\mu_1, \mu_2$ defined on a measurable space $\mathcal{Z}$, the TV distance acts as an Integral Probability Metric (IPM) over the class of all measurable functions bounded between 0 and 1:
\begin{equation}
    \mathrm{TV}(\mu_1, \mu_2) \;=\; \sup_{f: \mathcal{Z} \to [0,1]} \big| \mathbb{E}_{\mu_1}[f] - \mathbb{E}_{\mu_2}[f] \big|.
    \label{eq:tv_ipm}
\end{equation}
We use this property to bound both the score gap and the score drift.

\paragraph{Invariance of the exchange rate $\rho$.}
The proposition assumes without loss of generality that the scorer $A$ is bounded and normalized to unit range ($\sup A - \inf A = 1$). To see why this leaves the exchange rate $\rho$ unchanged, consider an arbitrary bounded scorer $A_{\text{raw}}$. Any affine transformation $A = \lambda A_{\text{raw}} + \beta$ (with $\lambda > 0$) shifts the mean scores by $\beta$ and scales them by $\lambda$. 

In the gap $\Delta(\delta) = \mathbb{E}_{Z_Q}[A] - \mathbb{E}_{Z_{P_\delta}}[A]$, the shift $\beta$ cancels out by the linearity of expectation, leaving $\Delta(\delta) = \lambda \Delta_{\text{raw}}(\delta)$. In the drift $m'(\delta) = \frac{d}{d\delta} \mathbb{E}_{Z_{P_\delta}}[A]$, the derivative of the constant $\beta$ is zero, leaving $m'(\delta) = \lambda m'_{\text{raw}}(\delta)$. 

Recall from Equation~\ref{eq:partials} that the exchange rate is $\rho = - \frac{\Delta(\delta)}{(1 - \alpha) m'(\delta)}$. Substituting the scaled components, the factor $\lambda$ cancels out perfectly from the numerator and denominator. Thus, any scaling or shifting of the scorer leaves the geometric slope $\rho$ identical, allowing us to strictly normalize $A$ to a unit range to interact with the Total Variation bounds.

\paragraph{Bounding the Gap $\Delta(\delta)$.} 
With $A$ bounded and normalized to $\sup A - \inf A = 1$, let $c = \inf A$. We define a shifted scoring function:
\begin{equation}
    \tilde{A}(z) \;=\; A(z) - c .
\end{equation}
By construction, $\tilde{A}(z) \in [0, 1]$ for all $z \in \mathcal{Z}$, which qualifies $\tilde{A}$ as a valid test function in the supremum of Equation~\ref{eq:tv_ipm}.

The score gap is $\Delta(\delta) = \mathbb{E}_{Z_Q}[A] - \mathbb{E}_{Z_{P_\delta}}[A]$. Substituting $A(z) = \tilde{A}(z) + c$, the constant $c$ cancels out:
\begin{equation}
    \Delta(\delta) \;=\; \mathbb{E}_{Z_Q}[\tilde{A} + c] - \mathbb{E}_{Z_{P_\delta}}[\tilde{A} + c] \;=\; \mathbb{E}_{Z_Q}[\tilde{A}] - \mathbb{E}_{Z_{P_\delta}}[\tilde{A}] .
\end{equation}
Taking the absolute value, we bound this specific difference by the supremum over all functions bounded in $[0, 1]$:
\begin{align}
    \big| \Delta(\delta) \big| \;&=\; \big| \mathbb{E}_{Z_Q}[\tilde{A}] - \mathbb{E}_{Z_{P_\delta}}[\tilde{A}] \big| \nonumber \\
    &\le\; \sup_{f: \mathcal{Z} \to [0,1]} \big| \mathbb{E}_{Z_Q}[f] - \mathbb{E}_{Z_{P_\delta}}[f] \big| \nonumber \\
    &=\; \mathrm{TV}(Z_Q, Z_{P_\delta}) \;=\; G(\delta) .
\end{align}
This completes the proof for the gap bound.

\paragraph{Bounding the Drift $m'(\delta)$.}
The drift is the rate at which the mean inlier score changes. Since $m'(\delta) > 0$ by assumption, it equals its absolute value, and by the definition of the derivative
\begin{equation}
    m'(\delta) \;=\; \lim_{\delta' \to \delta} \frac{|m(\delta') - m(\delta)|}{|\delta' - \delta|} \;=\; \lim_{\delta' \to \delta} \frac{\big| \mathbb{E}_{Z_{P_{\delta'}}}[A] - \mathbb{E}_{Z_{P_\delta}}[A] \big|}{|\delta' - \delta|} .
\end{equation}
The numerator is the absolute difference in expectations of the bounded scorer $A$ over two different inlier distributions. Using the exact same shifting argument as above, the shifted scorer $\tilde{A}$ belongs to the class of functions bounded in $[0, 1]$. Therefore, the numerator is bounded by the TV distance between the two nearby distributions,
\begin{equation}
    \big| \mathbb{E}_{Z_{P_{\delta'}}}[A] - \mathbb{E}_{Z_{P_\delta}}[A] \big| \;\le\; \mathrm{TV}(Z_{P_{\delta'}}, Z_{P_\delta}) .
\end{equation}
Substituting this upper bound into the limit gives
\begin{equation}
    m'(\delta) \;\le\; \limsup_{\delta' \to \delta} \frac{\mathrm{TV}(Z_{P_{\delta'}}, Z_{P_\delta})}{|\delta' - \delta|} \;=\; D(\delta) .
\end{equation}
\hfill $\square$

\section{Controlled Experiments}
\label{app:controlled}

This appendix details the controlled experiments of Section~\ref{sec:ce}, 
in which a pseudo-generated set $P_g$ mixes inliers degraded at level $\delta$ with hallucinations at fraction $\alpha$ (Equation~\ref{eq:mixture}) and is compared against a clean reference set $P_r$. Appendix~\ref{app:setup} describes the scenarios, the feature extractors and the evaluation grid. Appendix~\ref{app:degradations} defines the four degradations of inlier quality, the elastic distortion used in the main text together with additive Gaussian noise, Gaussian blur and JPEG compression, and verifies that each of them reaches the feature spaces. Appendix~\ref{app:extra_degradations} reports the results under the three additional degradations, and Appendix~\ref{app:extra-metrics} repeats the analysis with two additional precision/recall metrics, TopP\&R and $\alpha$-Precision/$\beta$-Recall.

\subsection{Scenarios and Evaluation Protocol}
\label{app:setup}

\begin{figure}[h]
\centering
\includegraphics[width=\textwidth]{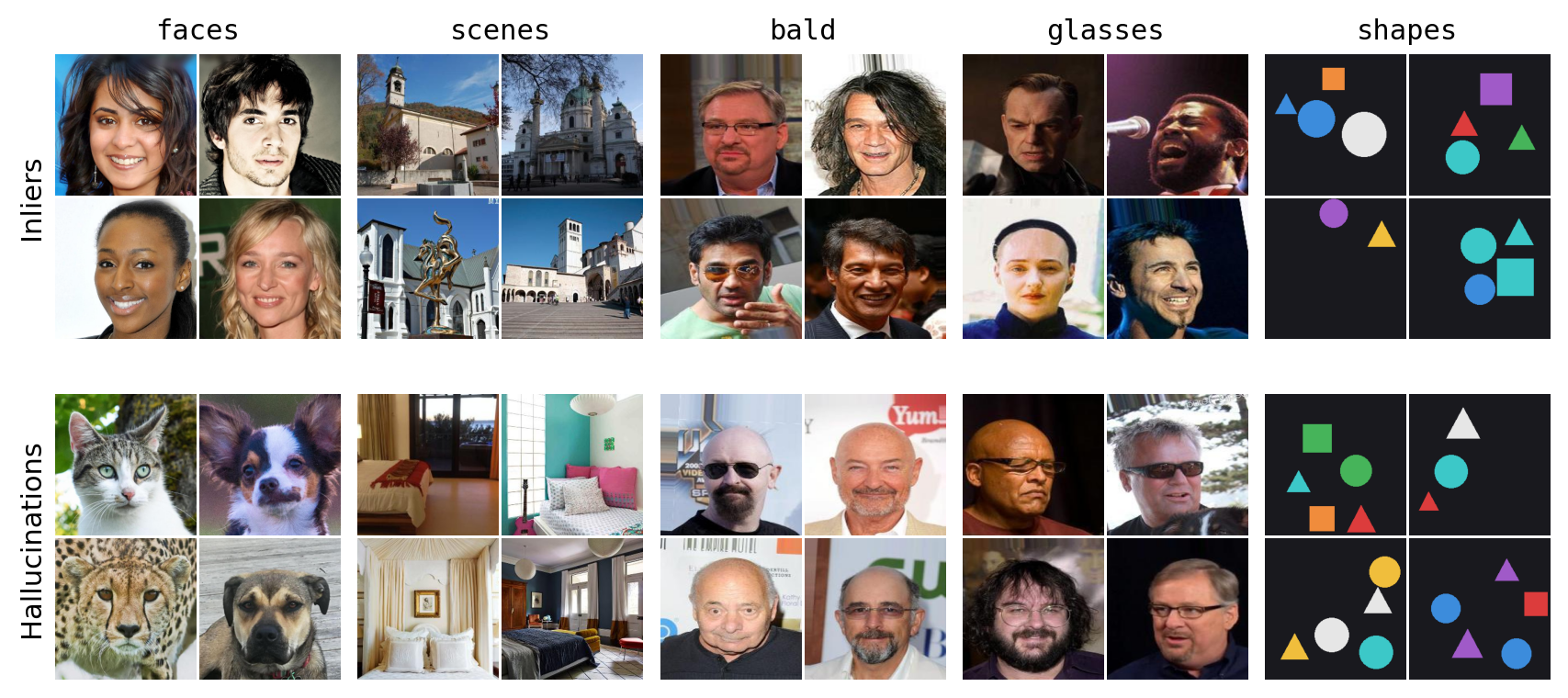}
\caption{Inliers and hallucinations of each scenario.}
\label{fig:datasets}
\end{figure}

Figure~\ref{fig:datasets} shows samples from the inlier and hallucination pools of each scenario, all pulled from Hugging Face\footnote{https://huggingface.co} (HF). The two severe scenarios pair semantically different datasets: in \texttt{faces}, inliers are CelebA-HQ faces (HF: \texttt{korexyz/celeba-hq-256x256}) and hallucinations are AFHQ animal faces (HF: \texttt{huggan/AFHQ}), and in \texttt{scenes}, inliers are LSUN churches (HF: \texttt{tglcourse/lsun\_church\_train}) and hallucinations are LSUN bedrooms (HF: \texttt{pcuenq/lsun-bedrooms}), centre-cropped to 256 pixels. The two slight scenarios, \texttt{bald} and \texttt{glasses}, split CelebA (HF: \texttt{tpremoli/CelebA-attrs}) by its attribute labels, stretched from $178\times218$ to $218\times218$ so that no crop removes the top of the head. Both pools are restricted to men labelled not young and not wearing a hat, so the held-out attribute is the only systematic difference between them. In \texttt{bald}, inliers have hair and exclude receding hairlines, so baldness is not the end of a range the inliers already span; in \texttt{glasses}, inliers wear no eyeglasses and hallucinations do. Finally, \texttt{shapes} is a synthetic dataset we created to test counting hallucinations. Each $256\times256$ image shows non-overlapping circles, squares and triangles in random colours on a dark background. Inliers contain 2, 4 or 6 objects and hallucinations contain 3 or 5, so every hallucinated count lies between two counts the inliers contain. The two pools have the same mean count, and object size is drawn independently of the count, so the area the objects cover does not separate them.

We embed images with three extractors. For InceptionV3 we use the TF-ported FID weights of \texttt{pytorch-fid} (\texttt{pt\_inception-2015-12-05}) and take the 2048-dimensional pool3 features of images resized to $299\times299$, so our FD in this space is the standard FID. For CLIP ViT-B/32 (HF: \texttt{openai/clip-vit-base-patch32}) we take the 512-dimensional projected image embedding, and for DINOv2 ViT-L/14 (HF: \texttt{facebook/dinov2-large}) the 1024-dimensional CLS token; both ViTs receive a $224\times224$ centre crop, normalised with the model's own mean and standard deviation. Precision, Recall, Density, Coverage and $A_{\mathrm{knn}}$ use $k=5$ neighbours, and MMD uses a Gaussian kernel of bandwidth 10 on L2-normalised features, as in CMMD \citep{jayasumana2024rethinking}. Each cell of the grid compares a pseudo-generated set $P_g$ of $N=9500$ samples with a fixed reference set $P_r$ of $N=9500$ clean inliers, drawn disjointly from the inlier pool; $|P_g|$ is the same in every cell, since FD is biased in the sample size. We sweep $\alpha \in \{0, 0.01, \dots, 0.10\}$ against 11 uniformly spaced levels of $\delta$ (Table~\ref{tab:deg_axes}), giving 121 cells per scenario and degradation. Cell $(\alpha,\delta)$ takes the first $N-\mathrm{round}(\alpha N)$ inliers degraded at $\delta$ and the first $\mathrm{round}(\alpha N)$ hallucinations of pools drawn once with a fixed seed, so moving along either axis changes only that parameter, and the four degradations differ only in how the inliers are rendered.

\subsection{Degradations of Inlier Quality}
\label{app:degradations}

We degrade inliers with four techniques, elastic distortion, additive Gaussian noise, Gaussian blur and JPEG compression. 
Each models a different rendering error that lowers the quality of the inliers and defines a one-parameter path $\delta \mapsto T_\delta$ applied in pixel space at the scenario's resolution ($W=256$, or $218$ for the attribute scenarios), before any extractor preprocessing, so every extractor receives the same degraded pixels. The degradation acts only on inliers. Three conventions hold for all four degradations. First, $\delta=0$ is the identity rather than a weak degradation, so the clean corner of the grid is the same set of features in every run. Second, for the stochastic degradations (elastic distortion and noise) each pool image keeps a single random draw that is scaled by $\delta$ rather than redrawn per level, so consecutive levels differ only in strength and the drift ceiling $D$, a secant between consecutive levels, does not measure resampling noise. Third, the levels are uniformly spaced, and their spacing $h$ is the secant step used for $D$. We describe each technique below, taking pixel values in $[0,1]$, and summarise their axes in Table~\ref{tab:deg_axes}.

\begin{table}[h]
\centering
\small
\caption{The four degradation axes. $h$ is both the level spacing and the secant step of the drift ceiling $D$. Top levels are quoted at $W=256$; all axes are relative to the width or to the dynamic range and transfer unchanged to the 218-pixel scenarios.}
\label{tab:deg_axes}
\begin{tabular}{llccc}
\hline
Degradation & $\delta$ measures & Range & $h$ & Top level \\
\hline
Elastic distortion & mean displacement (\% of $W$) & 0--5   & 0.5  & 12.8 px \\
Gaussian noise     & noise std (\% of range)       & 0--5   & 0.5  & $\sigma = 12.75/255$ \\
Gaussian blur      & blur std (\% of $W$)          & 0--0.4 & 0.05 & $\sigma = 1.02$ px \\
JPEG compression   & quality points below 100      & 0--80  & 10   & $q = 20$ \\
\hline
\end{tabular}
\end{table}

\paragraph{Elastic distortion.}
Elastic distortion models geometric rendering errors and follows \citet{simard2003best}. For an image $x$ of width $W$, two fields $\varepsilon_1,\varepsilon_2$ with i.i.d.\ $\mathcal{N}(0,1)$ entries are smoothed by a normalised Gaussian kernel $g_\sigma$ and scaled by an amplitude $s$, giving the displacement field $\mathbf{u}(\mathbf{p}) = s\,\big((g_\sigma * \varepsilon_1)(\mathbf{p}), (g_\sigma * \varepsilon_2)(\mathbf{p})\big)$, and each pixel is read from its displaced location, $\tilde{x}(\mathbf{p}) = x\big(\mathbf{p} + \mathbf{u}(\mathbf{p})\big)$, with bilinear interpolation and edge pixels replicated beyond the border. The smoothing width $\sigma = W/7$ rescales the $\sigma=4$ pixels used on MNIST to width $W$, so the distortion bends whole regions of the image at every resolution rather than adding fine texture. We depart from \citet{simard2003best} in drawing Gaussian rather than uniform noise and in setting $s$ through $\delta$. Each component of $\mathbf{u}(\mathbf{p})$ is Gaussian with standard deviation $s\|g_\sigma\|_2$ and the two are independent, so $\|\mathbf{u}(\mathbf{p})\|$ is Rayleigh distributed, and we define $\delta$ as its mean in percent of the image width,
\begin{equation}
\delta \;=\; \frac{100}{W}\, s\, \|g_\sigma\|_2 \sqrt{\pi/2},
\end{equation}
which is linear in $s$ and inverted for each level. We sweep $\delta$ from 0 to 5 in steps of $0.5$; at $\delta=5$, pixels move by 5\% of the width on average, about 13 pixels at $W=256$.

\paragraph{Additive Gaussian noise.}
Noise models sensor-like rendering errors. Each pixel and channel receives independent Gaussian noise, and the result is clipped to the valid range,
\begin{equation}
T_\delta(x) \;=\; \mathrm{clip}_{[0,1]}\big(x + \sigma_\delta\,\varepsilon\big), \qquad \varepsilon \sim \mathcal{N}(0, I), \qquad \sigma_\delta = \delta/100,
\end{equation}
so $\delta$ is the noise standard deviation in percent of the dynamic range. Clipping reflects the write-back to 8-bit and pulls the realised standard deviation slightly below the nominal one for pixels near the ends of the range. Each image keeps a single noise draw $\varepsilon$ that is scaled by $\sigma_\delta$. We sweep $\delta$ from 0 to 5 in steps of $0.5$, so the top level has $\sigma = 12.75/255$.

\paragraph{Gaussian blur.}
Blur models a loss of fine detail. Each image is convolved with an isotropic Gaussian kernel,
\begin{equation}
T_\delta(x) \;=\; g_{\sigma_\delta} * x, \qquad \sigma_\delta = \frac{\delta}{100}\,W \ \text{pixels},
\end{equation}
truncated at $3\sigma_\delta$ and reflect-padded. The scale is relative to the width, so the operation is the same at every resolution, and $\delta$ is the blur standard deviation in percent of $W$. We sweep $\delta$ from 0 to $0.4$ in steps of $0.05$, so the top level has $\sigma = 1.02$ pixels at $W=256$. The axis has a dead zone at its bottom: for $\delta \le 0.1$ ($\sigma_\delta \le 0.26$ pixels at $W=256$) the blurred image rounds back to the identical 8-bit image, so these levels are exactly the identity. We keep them so that $\delta=0$ remains the anchor of the axis; the dead zone ends at a slightly different $\delta$ for the 218-pixel scenarios.

\paragraph{JPEG compression.}
JPEG models compression artefacts. Each image is encoded and decoded with libjpeg at quality $q = 100-\delta$, so $\delta$ counts quality points below 100, and $\delta=0$ is the unencoded image rather than a quality-100 round trip. libjpeg applies 4:2:0 chroma subsampling at every quality, so only the scale of the quantisation tables varies along the axis; an encoder that switched subsampling partway would instead introduce a jump at a single level. We sweep $\delta$ from 0 to 80 in steps of 10, so the top level has $q=20$.

\begin{figure}[h]
\centering
\includegraphics[width=\textwidth]{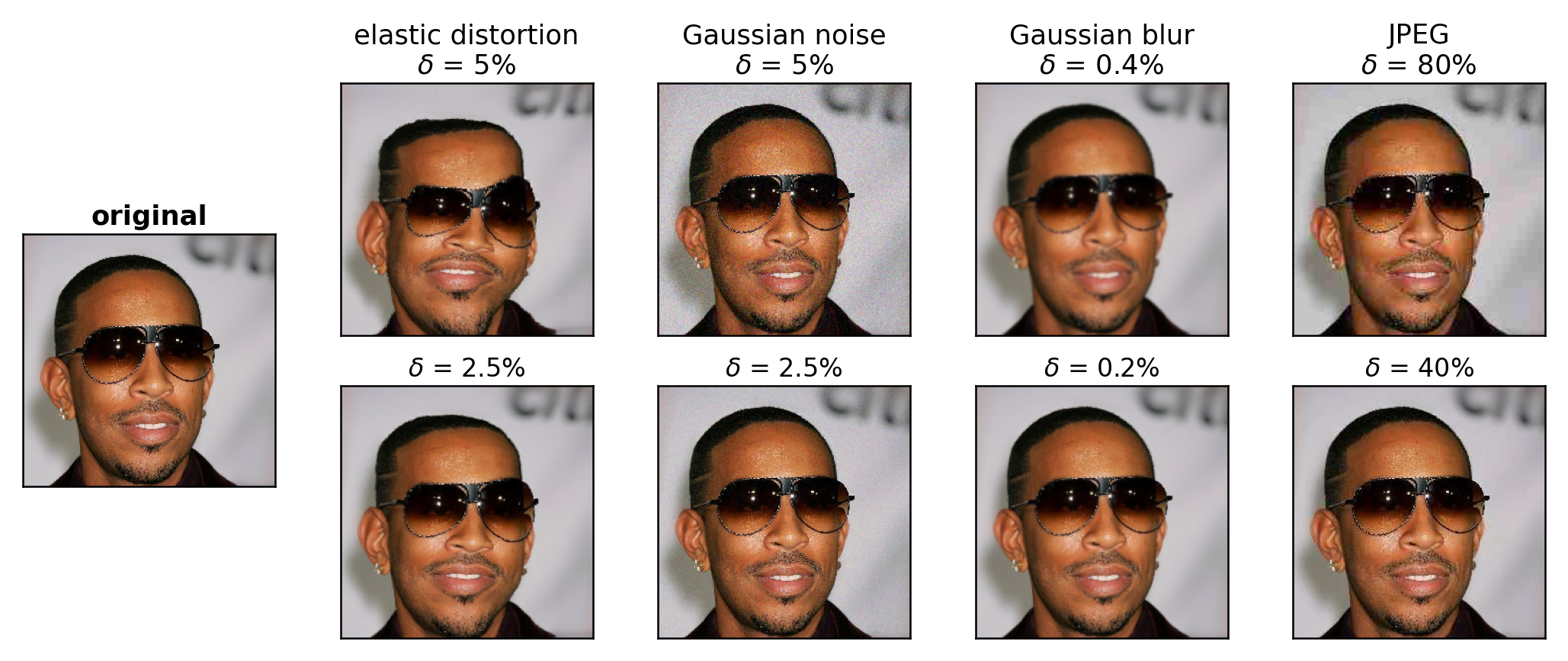}
\caption{A single inlier (left) and its degraded versions under each degradation (columns), at the highest degradation level used in our experiments (top row) and at an intermediate level (bottom row). Even at the highest degradation level the
semantics stay intact, and a human observer would still accept these as
reasonably good samples.}
\label{fig:deg_examples}
\end{figure}

\paragraph{Embedding shift.}
The degradations lower the quality of the inliers without changing their semantics, even at the highest degradation level used in our experiments (Figure~\ref{fig:deg_examples}). Under noise, blur and JPEG the degraded image is hard to tell apart from the original, and under elastic distortion the content is intact although edges and contours are visibly bent. In pixel space, however, every degradation changes the image substantially, and what matters for evaluation is whether the extractors register these changes. We measure this directly on the embeddings, without going through any metric. Let $T_\delta$ denote the degradation applied at level $\delta$, $\varphi$ the feature extractor, and $f_i^\delta = \varphi(T_\delta(x_i))$ the embedding of inlier $x_i$ degraded at level $\delta$, so that $f_i^0$ is the embedding of the clean image. Since every inlier is available both clean and degraded, we can follow each image individually and measure the mean distance its embedding travels from its clean position,
\begin{equation}
S(\delta) \;=\; \frac{1}{n}\sum_{i=1}^{n} \bigl\|f_i^\delta - f_i^0\bigr\|_2 .
\end{equation}
Distances in different feature spaces are not comparable, so we normalise $S(\delta)$ by the mean distance between two different clean images,
\begin{equation}
R \;=\; \frac{1}{n}\sum_{i=1}^{n} \bigl\|f_i^0 - f_{j(i)}^0\bigr\|_2 ,
\end{equation}
where each image $i$ is paired with another image $j(i) \neq i$ drawn at random from the same set. The ratio $S(\delta)/R$ is 0 when the extractor cannot see the degradation and 1 when degrading an image moves its embedding as far as replacing it with a different image of the dataset. We compute it on $n=2000$ \texttt{faces} inliers.

\begin{figure}[h]
\centering
\includegraphics[width=\linewidth]{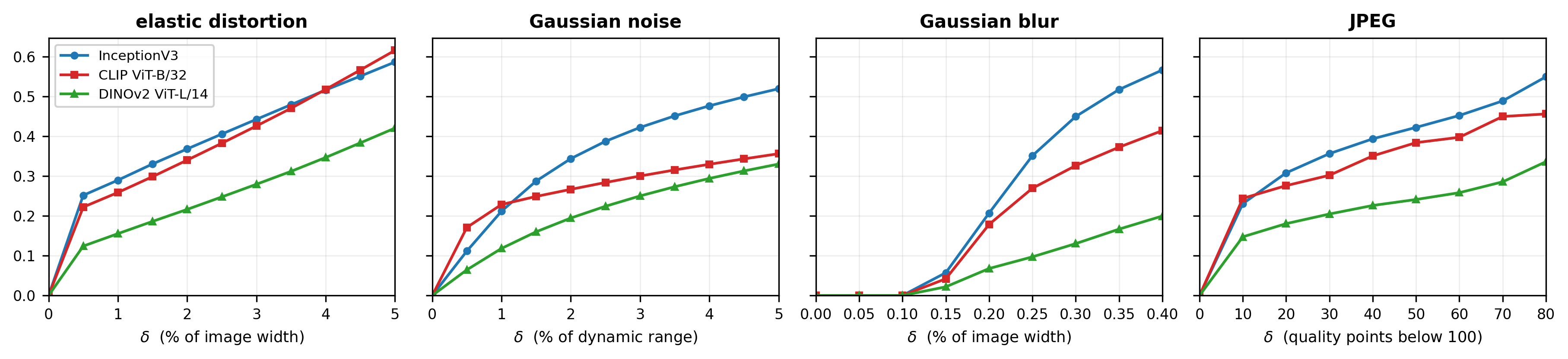}
\caption{Mean embedding shift $S(\delta)/R$ of $n = 2000$ \texttt{faces}
inliers, per degradation and extractor: the distance an embedding moves from its
clean position, relative to the distance between two different clean images. A
value of $0$ means the extractor cannot see the degradation; a value of $1$
means one degraded image has moved as far as a different sample of the pool. The
vertical axis is shared; each panel has its own $\delta$ units
(Table~\ref{tab:deg_axes}), so the panels are not to be read across.}
\label{fig:embedding_shift}
\end{figure}

Figure~\ref{fig:embedding_shift} shows that the embeddings move substantially
under every degradation, although the images look almost unchanged. At the top
of each axis one degraded image has moved between $0.20$ and $0.62$ of the
distance towards a different image of the dataset; under JPEG at
$\delta = 80\%$, which leaves a slightly softer but otherwise identical face,
Inception moves $0.55$, more than half that distance. This agrees with the
original analysis of FID, which already showed the metric increasing under
Gaussian noise and blur \citep{heusel2017gans}, and with
\citet{parmar2022aliased}, who found that low-level processing such as JPEG
compression and resizing, although designed to preserve perceptual quality,
changes FID substantially. The extractors track low-level changes that a human
would not perceive as a change in content, which is why these degradations
register in the metrics alongside hallucinations.

The response is strongly front-loaded under noise, JPEG and the elastic
distortion. The first step along each of these axes spans only
$10$--$12.5\%$ of its range and already produces $20$--$54\%$ of the total
shift; half the axis produces $59$--$80\%$ of it. This holds whether or not
the error is visible. Under JPEG the first step, $\delta = 10$ ($q = 90$), is
visually lossless and already reaches $42$--$54\%$ of the shift at
$\delta = 80$ ($q = 20$). The elastic distortion visibly bends edges and
contours at its upper levels, but its first step moves pixels by only
$1.28$ pixels on average and already produces $30$--$43\%$ of the shift at
$\delta = 5$. Blur is the exception: its first two levels lie in the dead
zone and produce no shift at all, and half its axis produces only
$34$--$43\%$. In none of the four families does degradation accumulate evenly
in these feature spaces, and in three of them leaving the clean distribution
at all costs most of what the full axis costs.

The extractors differ in sensitivity, but no one of them owns it: Inception
moves furthest under noise, blur and JPEG, CLIP under the elastic distortion ($0.62$
against Inception's $0.59$), and the spread between the most and the least
sensitive extractor is itself family-dependent, from $1.46\times$ under the
elastic distortion to $2.84\times$ under blur. The floor is consistent: DINOv2 moves
least in all twelve pairs, and its margin is widest under blur, the only one of
the four families that appears in its photometric augmentation set
\citep{caron2021emerging,oquab2024dinov2}, whereas InceptionV3 is a supervised
classifier trained with no such invariance. This matches
\citet{stein2023exposing}, who found that Inception features align poorly with
human judgments while DINOv2 features align considerably better.

\subsection{Exchange Rates under Additional Degradations}
\label{app:extra_degradations}

The degradations introduced above stand in for different rendering errors. A
generative model can lose fidelity in several ways, and warping, noise, loss of
sharpness and compression artefacts cover a reasonable range of them. In this
section we repeat the exchange-rate measurement under all four and compare how
the standard metrics behave when the fidelity error changes. Because $\delta$ is
in a different unit in each family, we rescale each exchange rate by the ratio of
the swept ranges of the two axes, which puts the
four families on one scale.

\begin{figure}[h]
\centering
\includegraphics[width=\textwidth]{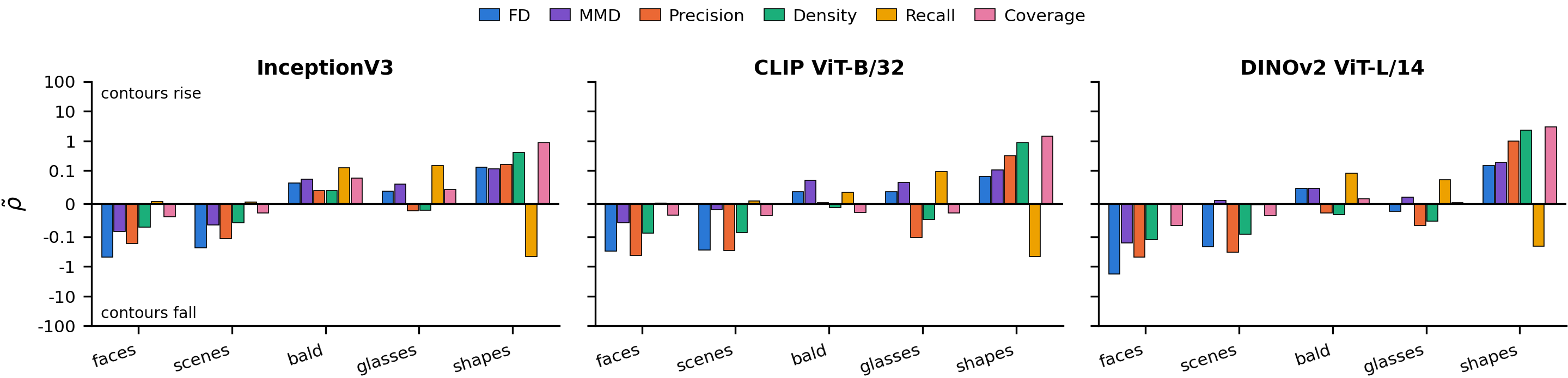}\\[-0.2em]
{\small (a) Elastic Distortion}\\[0.6em]
\includegraphics[width=\textwidth]{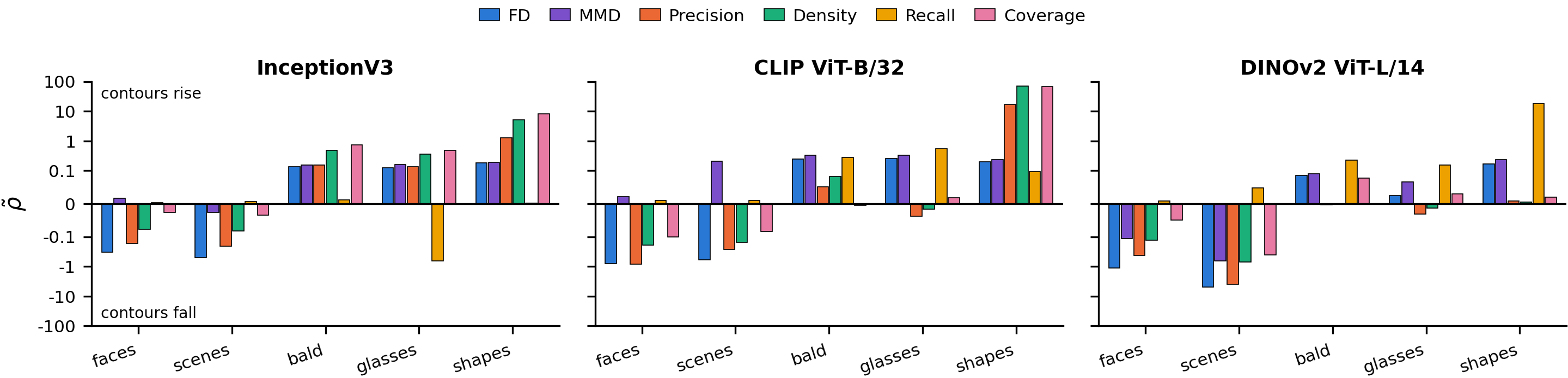}\\[-0.2em]
{\small (b) Additive Gaussian Noise}\\[0.6em]
\includegraphics[width=\textwidth]{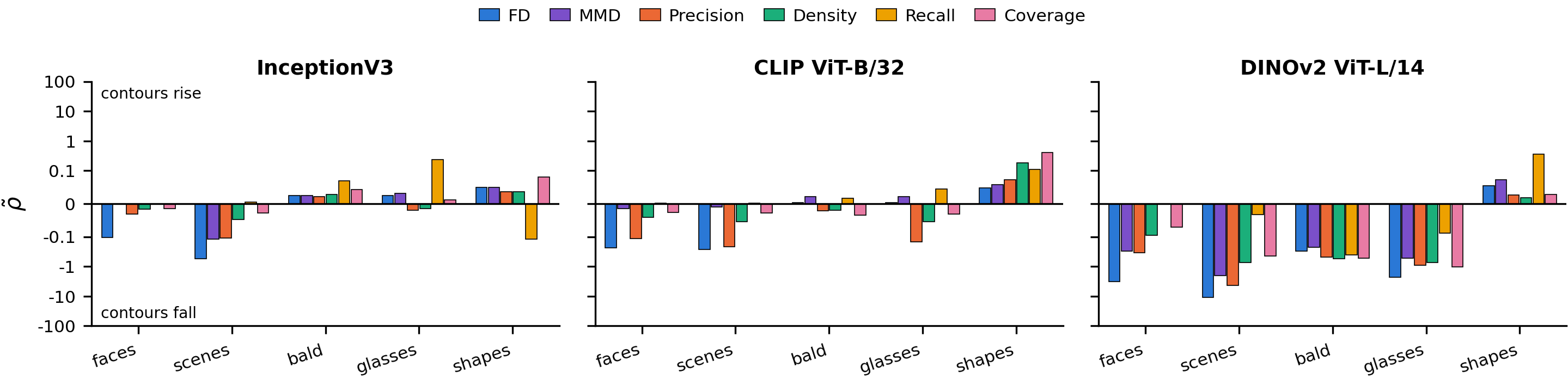}\\[-0.2em]
{\small (c) Gaussian Blur}\\[0.6em]
\includegraphics[width=\textwidth]{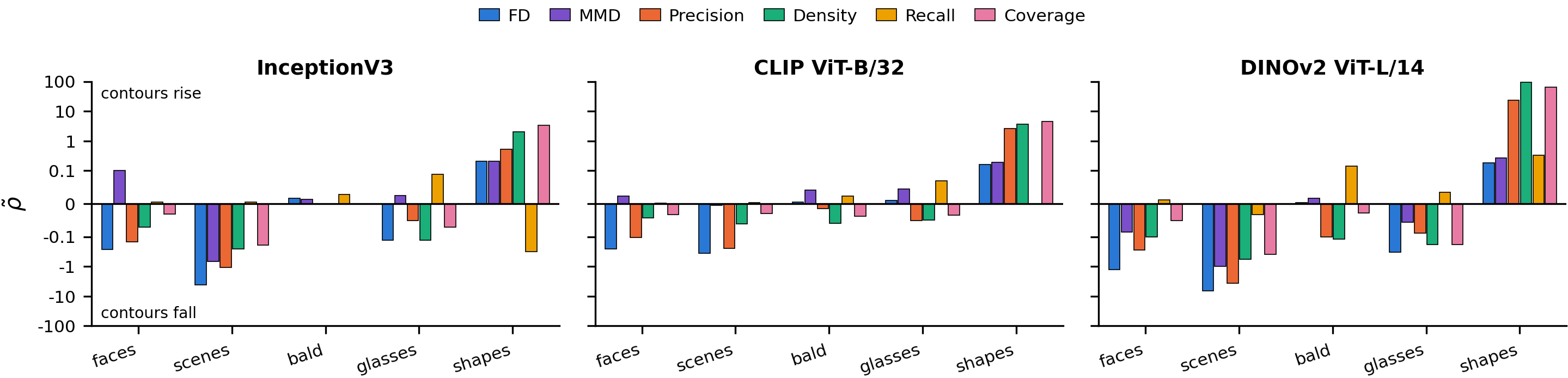}\\[-0.2em]
{\small (d) JPEG Compression}
\caption{Normalised exchange rate $\tilde\rho$ per scenario, metric and
extractor under four degradations: (a) the Elastic Distortion used in the main
text, (b) Additive Gaussian Noise, (c) Gaussian Blur and (d) JPEG Compression.
$\tilde\rho<0$: failures trade off; $\tilde\rho>0$: hallucinations improve the
metric; $\tilde\rho\approx0$: only inlier degradation registers. The vertical
axis is symmetric-logarithmic: linear within $\pm 0.1$, so the near-horizontal
bars keep their resolution and zero is drawn as zero, and logarithmic beyond it,
where each gridline is a further factor of ten.}
\label{fig:exchange_degradations}
\end{figure}

On \texttt{bald} and \texttt{glasses}, CLIP and Inception sit close to zero under
the Elastic Distortion, Gaussian Blur and JPEG, nearly all of those bars within
$\pm 0.1$, so only the loss of fidelity registers. Under Additive Gaussian Noise
most of them leave that band and turn positive. CLIP's FD and MMD reach $0.25$
and $0.33$ on \texttt{bald} and $0.26$ and $0.33$ on \texttt{glasses}, with
Recall at $0.55$, and Inception's Coverage and Density reach $0.75$ and $0.48$ on
\texttt{bald}. On those bars, adding hallucinations improves the score. DINOv2 on
the same two scenarios changes under a different error and in the other
direction. Near zero under Noise, JPEG and the Elastic Distortion, it falls to
$-2.29$ for FD, $-1.04$ for Coverage and $-0.91$ for Precision on
\texttt{glasses} under Gaussian Blur, and to between $-0.23$ and $-0.55$ on
\texttt{bald}. The largest change is on \texttt{scenes}, where DINOv2 is close to
neutral under the Elastic Distortion alone, with FD at $-0.21$ and Precision at
$-0.33$, and reaches $-4.95$, $-10.97$ and $-6.70$ for FD and $-3.9$, $-4.4$ and
$-3.7$ for Precision under Noise, Blur and JPEG. Inception does the same there
under JPEG only, its FD moving from between $-0.24$ and $-0.54$ under the other
three to $-4.19$. Two smaller changes are worth noting. MMD is negative on \texttt{faces} and \texttt{scenes} under the Elastic Distortion, for CLIP and for Inception, but turns positive on \texttt{faces} under Noise and JPEG for both extractors. On \texttt{scenes} it splits: CLIP reaches $0.21$ under Noise while Inception falls to $-0.68$ under JPEG. \texttt{faces} is the
one scenario on which all four degradations largely agree.

Across the four rendering errors we see the same four cases throughout. Bars near
zero, where the score follows the loss of fidelity and the hallucinations barely
show. Positive bars, where degrading the inliers past the hallucinations makes
the hallucinations improve the score. Intermediate bars, where the score trades
the two against each other. And bars far below zero, where the metric hardly
responds to the rendering error at all and the score follows the hallucinations
almost alone. The last case is the one a practitioner would want, and it is by
far the rarest. Each degradation family gives $90$ bars, one per scenario,
extractor and metric, so the four together give $360$. Of these, $194$ lie within
$\pm 0.1$ of zero, $71$ are positive, $80$ are intermediate, and only $15$ fall
below $-1$. Those $15$ are concentrated rather than spread: $13$ of them are
DINOv2 and the remaining two are Inception on \texttt{scenes} under JPEG, nine of
the $15$ are FD, and by rendering error they number one under the Elastic
Distortion, three under Noise, five under JPEG and six under Gaussian Blur. Both
concentrations follow Section~\ref{app:degradations}, where DINOv2 is the least
sensitive of the three extractors to every error and blur is the error it
registers least. Everywhere else the score moves with fidelity and with
hallucinations together, so a single number cannot say which of the two produced
it. Changing the rendering error changes which case a metric and extractor fall
into, but it does not decouple them. Even on the steepest bars the response to
fidelity remains finite, and no metric under any of the four degradations
isolates the hallucination rate.

\subsection{Additional precision/recall metrics}
\label{app:extra-metrics}

\begin{figure}[t]
  \centering
  \begin{subfigure}{\linewidth}\centering
    \includegraphics[width=\linewidth]{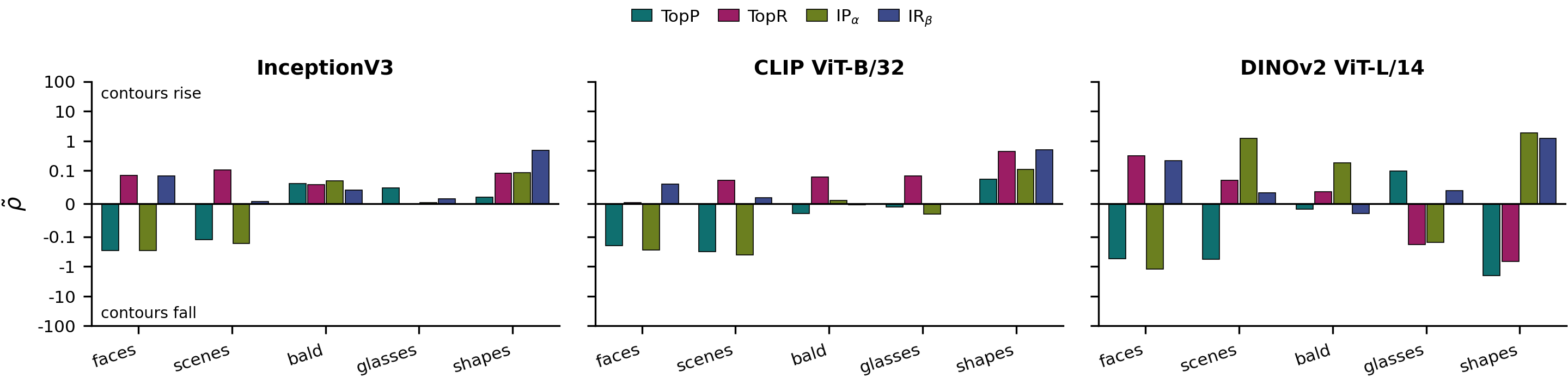}
    \caption{Elastic Distortion}
  \end{subfigure}\\[2pt]
  \begin{subfigure}{\linewidth}\centering
    \includegraphics[width=\linewidth]{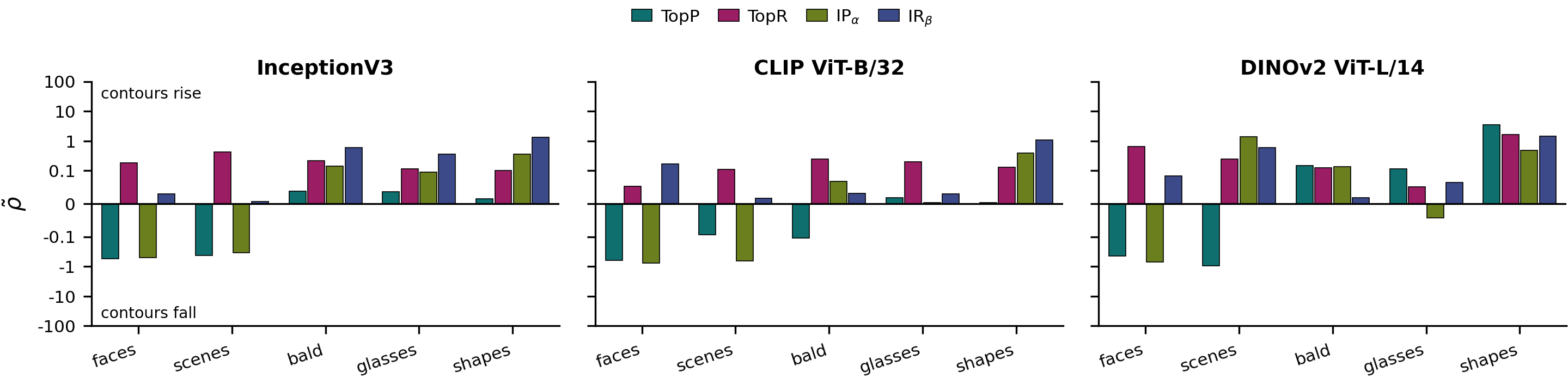}
    \caption{Additive Gaussian noise}
  \end{subfigure}\\[2pt]
  \begin{subfigure}{\linewidth}\centering
    \includegraphics[width=\linewidth]{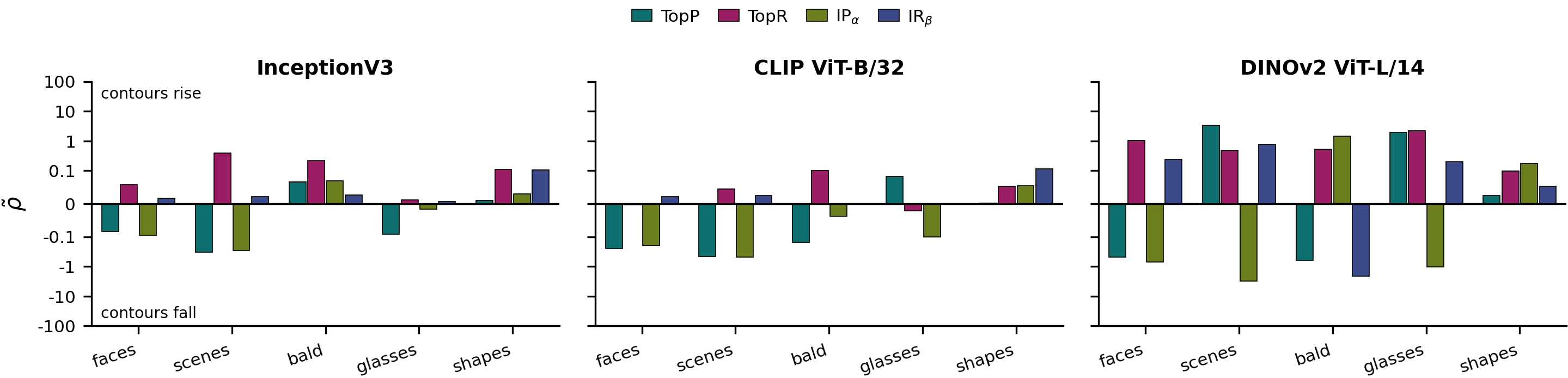}
    \caption{Gaussian Blur}
  \end{subfigure}\\[2pt]
  \begin{subfigure}{\linewidth}\centering
    \includegraphics[width=\linewidth]{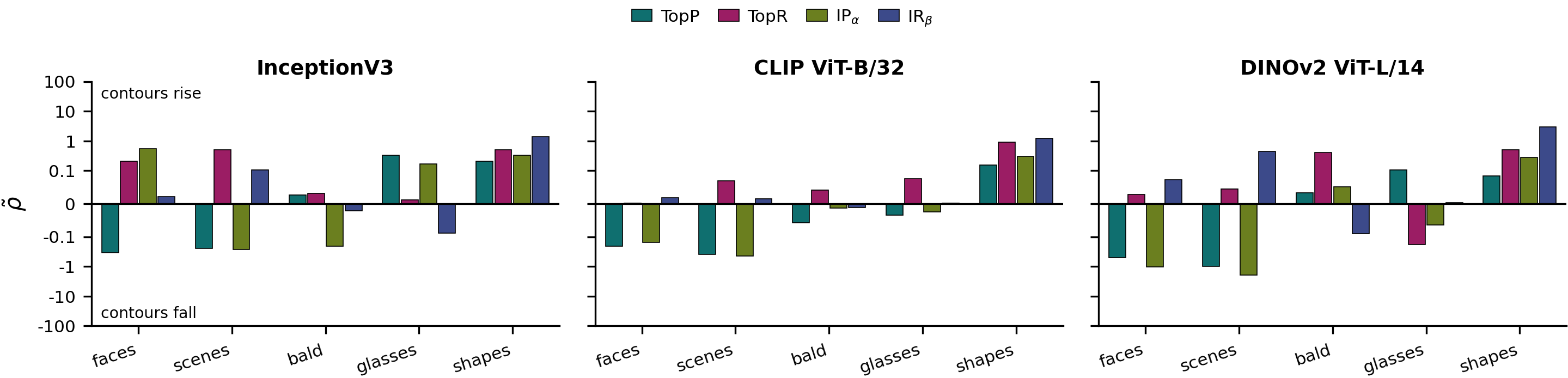}
    \caption{JPEG Compression}
  \end{subfigure}
  \caption{Normalised exchange rate $\tilde\rho$ for TopP, TopR, IP$_\alpha$ and IR$_\beta$, one panel per degradation family, on the same symmetric-log axis as the main exchange-rate figures (linear within $\pm 0.1$). Positive: hallucinations improve the score. Near zero: invariant to hallucinations. Negative: the two failures trade off, with $\tilde\rho \le -1$ meaning the metric tracks almost only hallucinations.}
  \label{fig:extra-metrics}
\end{figure}

In this section we evaluate two recently proposed metric pairs alongside the standard metrics of the main text: TopP\&R \citep{kim2023topp} and $\alpha$-Precision/$\beta$-Recall (IP$_\alpha$, IR$_\beta$) \citep{alaa2022faithful}. We use the same $(\alpha,\delta)$ grids, scenarios, feature extractors, degradation families and exchange-rate estimator as the main analysis; only the metric applied to the two feature sets changes. Figure~\ref{fig:extra-metrics} reports the normalised exchange rate $\tilde\rho$ for each family on a symmetric-log axis, linear within $\pm 0.1$.

The new metrics fall into the same four regimes as the standard ones, often in the same cells (DINOv2 examples). Hallucinations can improve the score ($\tilde\rho > 0.2$): IP$_\alpha$ reaches $+1.86$ on shapes under elastic warp, as Precision does ($+1.00$). The metric can be invariant to hallucinations and track only inlier quality ($|\tilde\rho| \le 0.2$): TopP stays near $+0.1$ on glasses under elastic, noise and JPEG, like Precision. The two failures can trade off ($-1 < \tilde\rho < -0.2$): TopP lies between $-0.56$ and $-0.45$ on faces under all four families, matching Precision. Or the metric can track almost only hallucinations ($\tilde\rho \le -1$): IP$_\alpha$ reaches $-3.04$ on scenes under blur, where Precision is $-4.40$. As before, the regime depends on the scenario, backbone and degradation family, so these metrics do not resolve the underdetermination either.

\section{Choosing the tail fraction}
\label{app:tail-fraction}

\begin{figure}[h]
    \centering
    \includegraphics[width=0.35\textwidth]{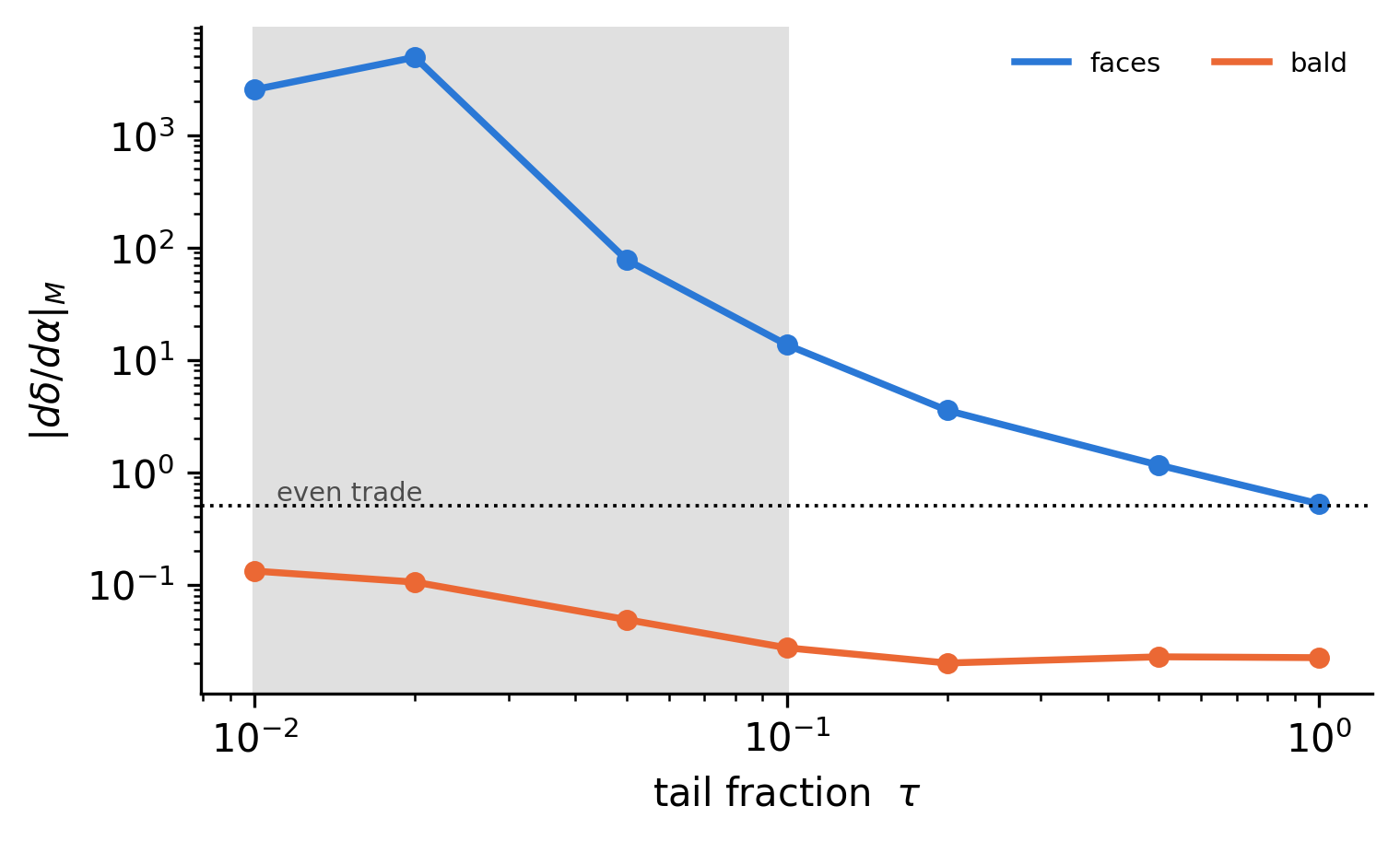}
\caption{Median $|\rho|$ of $A_{knn}$ in DINOv2 space against the tail
fraction $\tau$. $\tau = 1$ is the mean. The gray band marks the range of
$\alpha$ in the grid.}
\label{fig:agg-tau}

\end{figure}

In practice $\alpha$ is unknown, so the tail fraction $\tau$ can be set above
or below it. Figure~\ref{fig:agg-tau} sweeps $\tau$ from $0.01$ up to
$\tau = 1$, which is the mean. On \texttt{faces} $|\rho|$ is largest for small
$\tau$ and falls steadily as $\tau$ grows, from $13.6$ at $\tau = 0.10$ to
$0.52$ at the mean, where the contours are diagonal again. On \texttt{bald} it
stays near zero for every $\tau$, because $A_{knn}$ does not separate the
hallucinations and no tail can select them. 

\begin{figure}[h]
    \centering
    \includegraphics[width=0.75\textwidth]{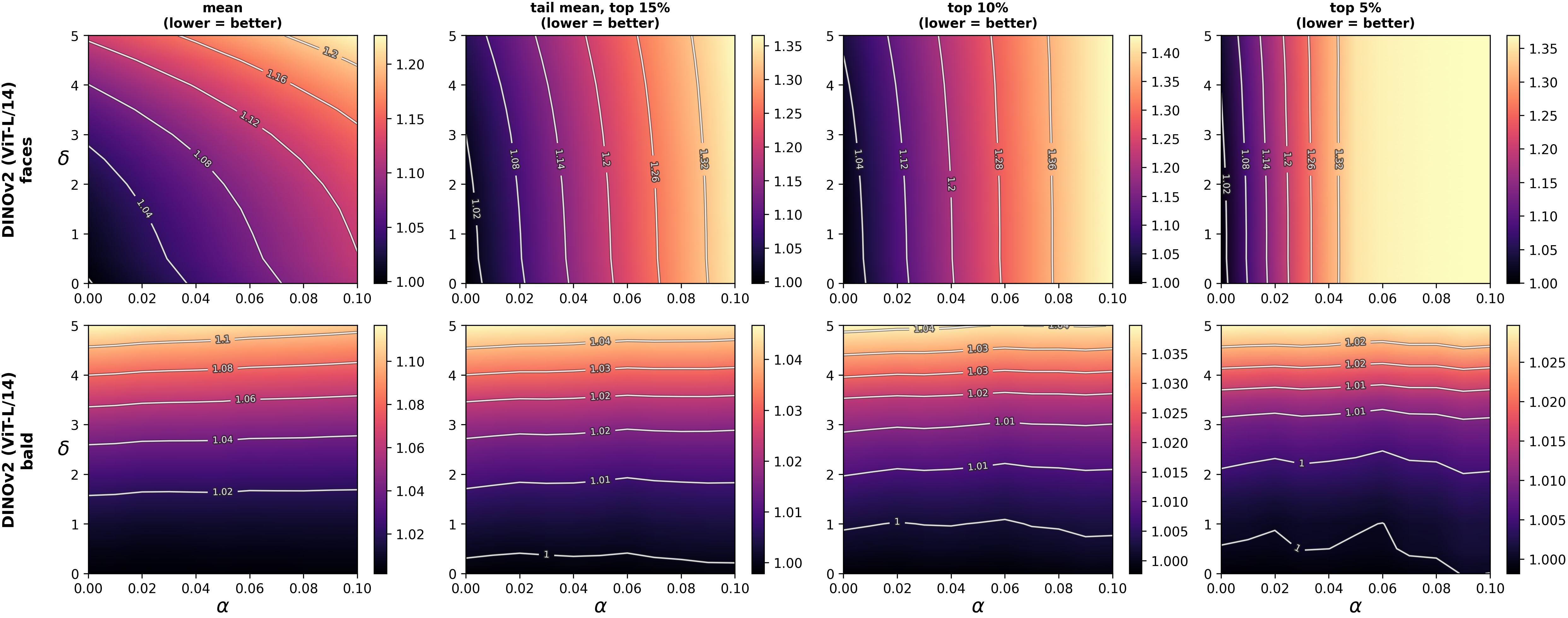}
\caption{$A_{knn}$ in DINOv2 space pooled by the mean and by the top $15\%$,
$10\%$ and $5\%$ of scores, on \texttt{faces} (top) and \texttt{bald}
(bottom).}
\label{fig:agg-contours}
\end{figure}

Figure~\ref{fig:agg-contours}
shows the full contours at four values of $\tau$. When $\tau > \alpha$ the
tail holds every hallucination together with the worst inliers, so it reacts
to both axes and the contours steepen as $\tau$ shrinks. When $\tau < \alpha$
the tail holds only hallucinations, and since they are not degraded the score
becomes a constant plane. In the top $5\%$ column the score is identical at
every $\delta$ once $\alpha \geq 0.05$ and changes only from $1.350$ to $1.370$
between $\alpha = 0.05$ and $0.10$. A tail narrower than the fraction of hallucinations
therefore stops measuring both failures, and a wider one dilutes the
hallucinations again.

\section{Ranking inversion}
\label{app:ranking}

We score three generators trained on CelebA-HQ at $256\times256$, all from released checkpoints: StyleGAN2 (\texttt{stylegan2-celebahq-256x256.pkl}, from the StyleGAN2 models released with the official StyleGAN3 code\footnote{\url{https://github.com/NVlabs/stylegan3}}), DDPM (HF: \texttt{google/ddpm-ema-celebahq-256}) and LDM (HF: \texttt{CompVis/ldm-celebahq-256}). We generate 10{,}000 samples from each model, sampling DDPM with its ancestral sampler at 1000 steps and LDM with DDIM at 200 steps, and compare them with a reference set of 10{,}000 CelebA-HQ images. The extractors, the metric hyperparameters and $A_{\mathrm{knn}}$ are the same as in Appendix~\ref{app:controlled}.

Table~\ref{tab:zoo-scores} gives the scores behind the ranks of Table~\ref{tab:zoo-ranks}. FD, MMD, Precision, Density and Coverage place StyleGAN2 first in every feature space, often by a wide margin. In Inception space its FD is 9.0 against 14.2 for LDM and 26.9 for DDPM, and its Density is 1.10 against 0.82 and 0.50. Recall is the exception and places StyleGAN2 last in CLIP and DINOv2 space. Like Coverage, it asks whether the generated set covers the reference, so it is not an instrument for hallucinations. The tail orders the models differently. DDPM has the lowest tail in every space. StyleGAN2 has the highest in CLIP and DINOv2, where its worst 1\% of samples is as far from the reference as the reference set's own worst 1\%, and in Inception space it lies between the two diffusion models.

To test which ordering is right, three annotators rated, for each model, the 100 samples with the highest $A_{\mathrm{knn}}$ in DINOv2 space, the top 1\% of its 10{,}000, on the following scale:
\begin{itemize}
\item[1] A face a real photograph could show. It may be blurry, grainy or badly rendered, which the rating does not ask about. Slight artifacts on edges or in the background are ignored.
\item[2] A face, but a required part is missing, duplicated, highly distorted or at an unrealistic location, something no real photograph could show. Pose, occlusion, cropping or an object in front of the face do not count.
\item[3] Parts of a face are present (skin, hair, an eye-like region) but do not assemble into a face. No photograph of a person could produce this arrangement.
\item[4] No person in the image: texture, an object, or nothing recognisable.
\end{itemize}
The scale asks whether a sample belongs to the target, not how well it is rendered, so a poor inlier is rated 1 and only hallucinations are rated 2 to 4. 

\begin{figure}[t]
\centering
\includegraphics[width=\textwidth]{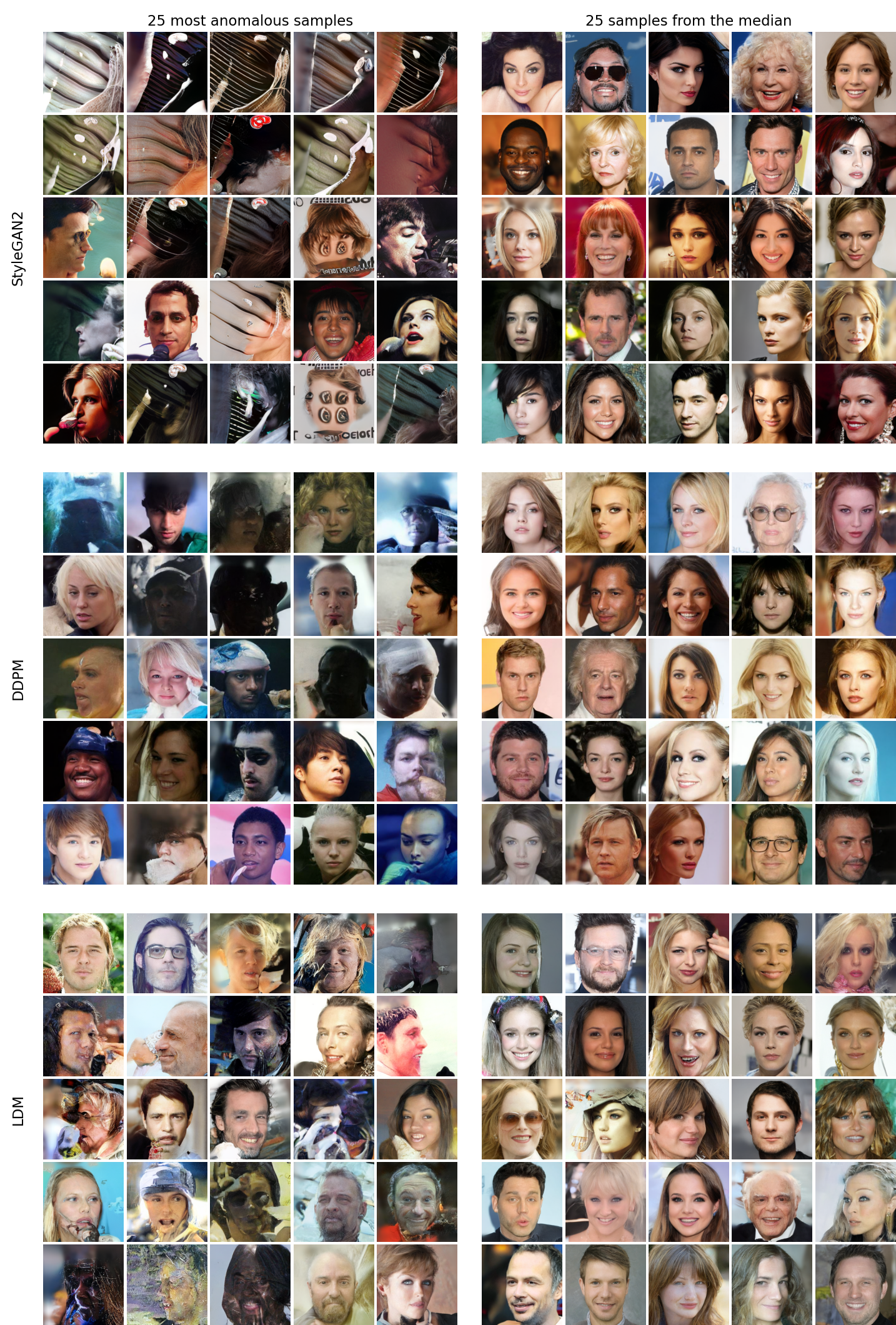}
\caption{The 25 most anomalous samples of each generator (left) beside 25 samples from the middle of the same ranking (right), ordered by $A_{\mathrm{knn}}$ in DINOv2 space. StyleGAN2's most anomalous samples are largely not faces, while both diffusion models' remain coherent, but its median samples are visibly better. StyleGAN2 therefore has more hallucinations (larger $\alpha$) but better inliers (smaller $\delta$), the trade of Proposition~\ref{prop:contour}, and FD, MMD, Precision and Density rank it above both diffusion models (Table~\ref{tab:zoo-ranks}).}
\label{fig:tails-extremes}
\end{figure}

Figure~\ref{fig:tails-extremes} shows, for each model, the 25 samples with the highest $A_{\mathrm{knn}}$ in DINOv2 space beside 25 samples from the middle of the same ranking.

\begin{table}[h]
\caption{Raw scores behind Table~\ref{tab:zoo-ranks}, for every metric in every feature space. Lower is better for FD, MMD and Tail$_{0.01}$, and higher for the others. Tail$_{0.01}$ is the mean of the top 1\% of $A_{\mathrm{knn}}$ scores.}
\label{tab:zoo-scores}
\begin{center}
\scriptsize
\setlength{\tabcolsep}{3pt}
\begin{tabular*}{\textwidth}{@{\extracolsep{\fill}}lrrrrrrr}
\multicolumn{1}{c}{\bf Model} &\multicolumn{1}{c}{\bf FD} &\multicolumn{1}{c}{\bf MMD} &\multicolumn{1}{c}{\bf Precision} &\multicolumn{1}{c}{\bf Density} &\multicolumn{1}{c}{\bf Recall} &\multicolumn{1}{c}{\bf Coverage} &\multicolumn{1}{c}{\bf Tail$_{0.01}$}
\\ \hline \\
\multicolumn{8}{l}{\bf InceptionV3} \\
StyleGAN2 & 9.026 & 0.067 & 0.780 & 1.105 & 0.547 & 0.892 & 0.962 \\
DDPM & 26.876 & 0.374 & 0.657 & 0.500 & 0.257 & 0.519 & 0.958 \\
LDM & 14.204 & 0.117 & 0.721 & 0.815 & 0.552 & 0.827 & 0.981 \\
\hline
\multicolumn{8}{l}{\bf CLIP ViT-B/32} \\
StyleGAN2 & 5.616 & 0.260 & 0.865 & 0.838 & 0.290 & 0.738 & 0.994 \\
DDPM & 6.486 & 0.370 & 0.775 & 0.502 & 0.365 & 0.664 & 0.968 \\
LDM & 7.062 & 0.359 & 0.822 & 0.662 & 0.435 & 0.670 & 0.984 \\
\hline
\multicolumn{8}{l}{\bf DINOv2 ViT-L/14} \\
StyleGAN2 & 143.304 & 0.173 & 0.846 & 1.012 & 0.418 & 0.818 & 0.999 \\
DDPM & 163.662 & 0.241 & 0.809 & 0.699 & 0.484 & 0.737 & 0.956 \\
LDM & 245.417 & 0.412 & 0.805 & 0.711 & 0.455 & 0.644 & 0.985 \\
\hline
\end{tabular*}
\end{center}
\end{table}

\end{document}